\documentclass[10pt,twocolumn,letterpaper]{article}
\def\leapbotarxiv{1}

\ifdefined\leapbotarxiv\else
  \documentclass[10pt,twocolumn,letterpaper]{article}
\fi

\ifdefined\leapbotarxiv
  \usepackage[pagenumbers]{cvpr}
\else
  \usepackage[review]{cvpr}
\fi

\usepackage{microtype}

\usepackage{cuted}
\usepackage{currfile}
\usepackage{caption}

\usepackage{multirow}
\usepackage{bm}
\usepackage{xspace}

\newcommand{\method}{LeapBot-CE\xspace}

\usepackage{placeins}
\newcommand{\CodecDownloadMean}{48.78}
\newcommand{\CodecDownloadMedian}{42.86}
\newcommand{\CodecDownloadTail}{97.33}

\newcommand{\RawDownloadMean}{3189.58}
\newcommand{\RawDownloadMedian}{3166.88}
\newcommand{\RawDownloadTail}{3435.02}

\newcommand{\BeforeUplinkMean}{11.37}

\newcommand{\AfterUplinkMean}{13.44}

\newcommand{\ProfileUplinkMin}{7.93}
\newcommand{\ProfileUplinkMax}{14.61}
\newcommand{\BeforeDownlinkMean}{86.94}

\newcommand{\AfterDownlinkMean}{93.65}

\newcommand{\ProfileDownlinkMin}{85.50}
\newcommand{\ProfileDownlinkMax}{95.97}

\newcommand{\CodecSerialMedian}{2.36}

\newcommand{\CodecSerialRate}{0.423}

\newcommand{\RawSerialMedian}{5.80}

\newcommand{\RawSerialRate}{0.170}
\newcommand{\CloudPrefillMean}{32.51}
\newcommand{\CloudPrefillMedian}{32.45}
\newcommand{\CloudPrefillTail}{32.75}
\newcommand{\CloudCodecMean}{0.106}
\newcommand{\CloudCodecMedian}{0.106}
\newcommand{\CloudCodecTail}{0.107}
\newcommand{\EdgeVisionMean}{29.82}
\newcommand{\EdgeVisionMedian}{28.52}
\newcommand{\EdgeVisionTail}{36.57}
\newcommand{\CodecKvMean}{4.72}
\newcommand{\CodecKvMedian}{4.64}
\newcommand{\CodecKvTail}{5.08}
\newcommand{\RawKvMean}{131.72}
\newcommand{\RawKvMedian}{130.48}
\newcommand{\RawKvTail}{141.65}
\newcommand{\EdgeDenoiseMean}{1990.15}
\newcommand{\EdgeDenoiseMedian}{1989.44}
\newcommand{\EdgeDenoiseTail}{2017.07}

\definecolor{cvprblue}{rgb}{0.21,0.49,0.74}
\usepackage[pagebackref,breaklinks,colorlinks,allcolors=cvprblue]{hyperref}

\def\confName{CVPR}
\def\confYear{2027}
\newcommand{\papertitle}{LeapBot-CE: Learning Cloud-Edge Interfaces\\for Asynchronous World Action Models}

\title{\papertitle}

\ifdefined\leapbotarxiv
\usepackage{colortbl}
\author{%
Daojie Peng\textsuperscript{1}\quad
Pei Liu\textsuperscript{1}\quad
Nan Zheng\textsuperscript{4}\\
Zheng Li\textsuperscript{1}\quad
Lang Zhang\textsuperscript{2,\ensuremath{\dagger}}\quad
Mingyue Feng\textsuperscript{2}\quad
Yaonong Wang\textsuperscript{2}\quad
Jun Ma\textsuperscript{1,3,*}\\[0.4em]
{\normalsize\textsuperscript{1}The Hong Kong University of Science and Technology (Guangzhou)}\\
{\normalsize\textsuperscript{2}Leapmotor}\\
{\normalsize\textsuperscript{3}The Hong Kong University of Science and Technology}\\
{\normalsize\textsuperscript{4}Southeast University}\\[0.3em]
{\small\textsuperscript{\ensuremath{\dagger}}Project leader.\quad
\textsuperscript{*}Corresponding author.}\\[0.3em]
{\small Code: \url{https://github.com/LeapWM/leapbot-ce}\quad
\href{https://daojiepeng.github.io/LeapBot-CE}{Project website}}%
}

\makeatletter
\patchcmd{\@maketitle}{\vspace*{12pt}}{\vspace*{0pt}}{}{%
  \PackageError{leapbot-arxiv}{Cannot adjust title bottom spacing}{}%
}
\patchcmd{\@maketitle}{\vspace*{24pt}}{\vspace*{12pt}}{}{%
  \PackageError{leapbot-arxiv}{Cannot adjust title author spacing}{}%
}
\makeatother
\hypersetup{%
  pdftitle={LeapBot-CE: Learning Cloud-Edge Interfaces for Asynchronous World Action Models},
  pdfauthor={Daojie Peng, Lang Zhang, Pei Liu, Nan Zheng, Zheng Li, Mingyue Feng, Yaonong Wang, Jun Ma}
}

\newcommand{\mainref}[1]{\ref{#1}}

\else
\author{First Author\\
Institution1\\
Institution1 address\\
{\tt\small firstauthor@i1.org}
\and
Second Author\\
Institution2\\
First line of institution2 address\\
{\tt\small secondauthor@i2.org}
}
\fi

\begin{document}
\maketitle
\begin{strip}
\centering
\includegraphics[width=\textwidth]{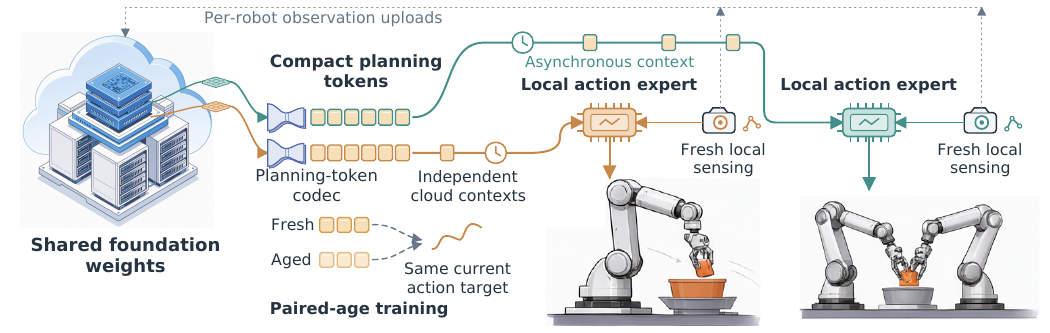}
\captionsetup{hypcap=false}
\captionof{figure}{\textbf{Remote foundation capacity, local action adaptation.}
LeapBot-CE trains a compact planning-token interface so that an embodiment-specific action expert can use aged cloud context with current local sensing.
The cloud-cluster concept shares foundation weights while keeping robot-specific contexts independent; gray dotted paths show each robot's observation upload over shared network transport.
The single-arm and dual-arm policies are adapted separately in our experiments.}
\label{fig:teaser}
\captionsetup{hypcap=true}
\end{strip}

\begin{abstract}

Remote deployment allows robots to access large embodied foundation models, but inference latency can make cloud representations stale before they are used for action generation. We introduce \method, a training and deployment interface that decouples remote model computation from local action adaptation. A planning-token codec compresses a pretrained video expert's per-layer states into compact tokens, which a local action expert combines with current visual and proprioceptive inputs to generate actions. To make this interface robust to temporal mismatch, paired-age supervision trains with fresh and stale cloud representations paired with the same current observations and action target, keeping backbone weights fixed while optimizing interface adapters. Using a 5B cloud backbone and a 1.02B local action expert, \method retains 77.7\% of synchronous success on LIBERO and 93.8\% on RoboTwin at a 40-step delay window, twice the training window. At this delay, removing stale-condition supervision reduces LIBERO success from 70.7\% to 4.4\%, highlighting the importance of explicitly training under temporal mismatch. The codec reduces the dynamic planning payload by $105\times$ to 0.34\,MB, and we further profile the cloud-robot split on an RTX 4090D and Jetson AGX Orin. These results demonstrate that an interface trained across temporal mismatch can support local action adaptation using compact cloud representations at delays beyond those encountered during training.
\end{abstract}

\section{Introduction}
\label{sec:intro}

\begin{figure*}[t]
    \centering
    \includegraphics[width=\textwidth]{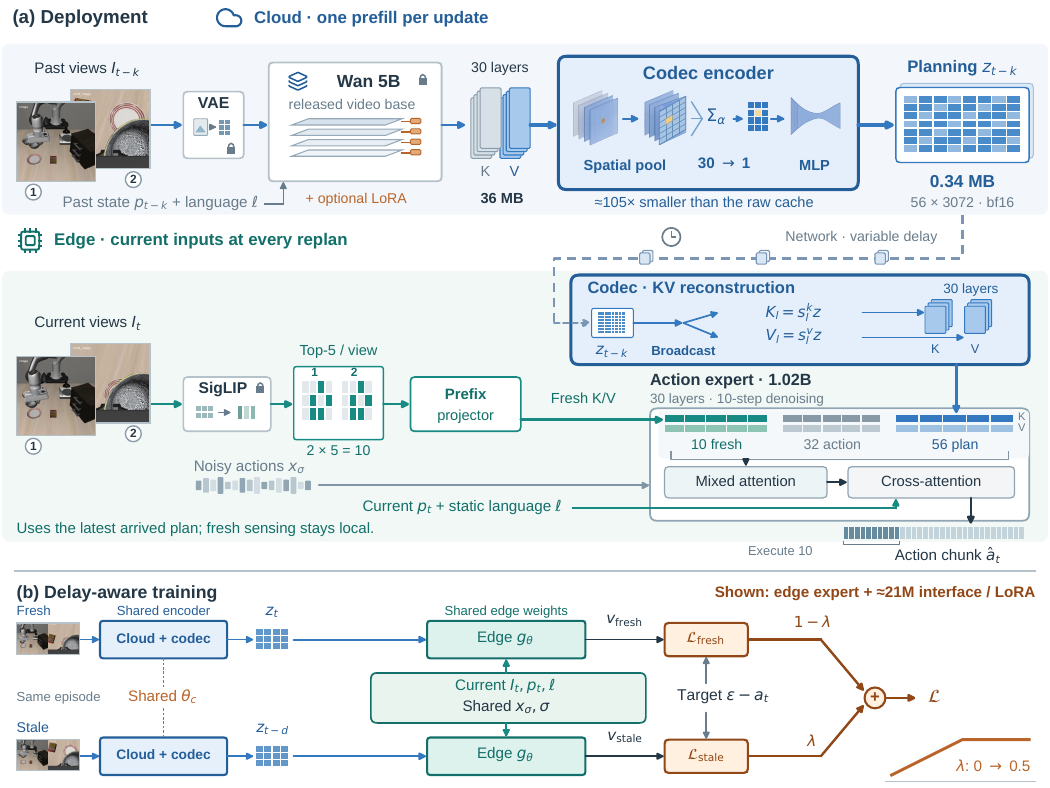}
    \caption{\textbf{Planning tokens connect cloud computation with fresh edge grounding.}
    \textbf{(a) Deployment:} the cloud codec encoder spatially pools, depth-mixes, and compresses values from one Wan prefill into $z$ (56 tokens, 0.34\,MB on LIBERO).
    A separate edge reconstruction stage broadcasts $z$ to 30 layers with learned K/V scales.
    Planning KV, projected current-view tokens, and action KV join mixed attention; current proprioception and static language enter cross-attention.
    Stacked cards are simultaneous camera views; each replan uses the latest arrived payload with current local inputs.
    The dashed packet route denotes network transport, distinct from solid computation paths.
    \textbf{(b) Training:} same-episode fresh/stale payloads use shared cloud/codec and edge weights.
    Both calls share current observations, noisy actions $x_\sigma$, timestep $\sigma$, and flow target $\epsilon-a_t$.
    Their losses combine as $(1-\lambda)\mathcal{L}_{\rm fresh}+\lambda\mathcal{L}_{\rm stale}$, with $\lambda$ ramped to 0.5.
    The illustrated LoRA-enabled configuration trains the edge expert and approximately 21M interface/LoRA parameters; the video backbone, VAE, SigLIP, and text encoder remain frozen.}
    \label{fig:main}
\end{figure*}

A scalable embodied model should serve robots whose onboard compute does not grow with the foundation model.
As in remotely served language models, the expensive backbone can reside in shared infrastructure while a specialized consumer acts on its output.
Robotics adds a temporal constraint: the world continues moving during the remote call, and the robot must choose an action for its current state.
This makes the interface between foundation computation and embodiment-specific action generation a central part of the learning problem (Fig.~\ref{fig:teaser}).

World Action Models (WAMs) provide a concrete setting for this separation.
They combine large video-generation backbones with action experts that decode manipulation commands from internal video features~\cite{yuan2026fastwam,lingbotva2026,motus2026}.
Moving the backbone to the cloud accommodates its memory and computation, but each returned representation describes a past observation.
A compact local model must learn which information remains useful and how to combine it with current sensing.
The deployment goal is therefore more demanding than executing a pretrained policy at a different rate.

Existing asynchronous policies and hierarchical controllers separate slow planning from fast action generation~\cite{saxena2023mrest,shukor2025smolvla,tang2025vlash,yan2026acting}.
AHA-WAM reuses video-model context in an asynchronous WAM~\cite{ahawam2026}.
These advances motivate a representation-level question: can a released world-model backbone support an action expert trained explicitly for aged cloud conditions, through an interface small enough to cross a network?
For a WAM, the natural source is its layer-wise KV cache, but the raw cache costs approximately 36\,MB per replan.

\method instantiates this cloud-edge paradigm with an action-aware representation interface for asynchronous WAMs (Fig.~\ref{fig:main}).
The cloud computes one video-expert prefill and compresses its values to a single token map.
The robot broadcasts that map to the action-attention layers, alongside selected features from current views and current proprioception.
Training pairs fresh and stale cloud representations with the same current observations and action target.
This teaches the local expert to operate across the temporal mismatch inherent in remote foundation-model calls.
The backbone weights stay fixed, while the action expert and codec co-adapt.

The evidence follows this division of labor.
Under frame-delay evaluation, \method retains 77.7\% and 93.8\% of synchronous success on LIBERO and RoboTwin at twice its trained delay window.
Ablations show that stale-condition supervision provides delay tolerance, while the current-view prefix improves action accuracy.
The dynamic planning payload is $105\times$ smaller than the raw cache, and a 4090D/Orin deployment measures the resulting communication benefit.
The broader opportunity is to scale the remote foundation stage independently of the embodiment-side expert, keeping the robot's action interface compact as foundation models grow.

\textbf{Contributions.}
\begin{enumerate}[leftmargin=*,itemsep=1pt,topsep=2pt]
    \item \textbf{An action-aware cloud-edge interface for asynchronous WAMs.}
    We separate remote foundation computation from embodiment-specific action adaptation through a learned planning-token codec.
    It compresses a 36.1\,MB layer-wise cache to 0.34\,MB ($105\times$), while the local expert combines returned tokens with current vision and proprioception.
    \item \textbf{Paired-age training for action adaptation.}
    Paired-age flow matching jointly trains the codec and local expert using fresh and stale cloud conditions paired with the same current observations and action target.
    On LIBERO, this yields 70.7\% success at $D=40$ versus 4.4\% without stale-condition supervision.
    \item \textbf{Generalization beyond training delays and hardware validation.}
    Delay sweeps span four LIBERO suites and 50 RoboTwin tasks.
    With eight-step execution, RoboTwin success remains 75.1\% (85.6\% retention) at $D=80$, four times the maximum training delay.
    Mechanism ablations identify the roles of temporal training and current sensing; 4090D/Orin profiling quantifies communication and local-compute costs.
\end{enumerate}

\section{Related Work}
\label{sec:related}

\textbf{World models as action backbones.}
Video generation supplies representations and predictive structure for robot learning.
FastWAM couples a video expert and an action expert through mixed attention~\cite{yuan2026fastwam,wan2025wan}; LingBot-VA learns causal video--action dynamics~\cite{lingbotva2026}, and Motus develops a latent action world model~\cite{motus2026}.
OpenWAM and StarWAM explore modular world-action pretraining and expert architectures~\cite{openwam2026,starwam2026}.
\method builds on this internal representation interface and trains its action consumer for network-aged conditions.

\textbf{Asynchronous and hierarchical robot policies.}
Multi-rate policies separate semantic reasoning from reactive control~\cite{saxena2023mrest,han2024dpvla,zhang2025hirt}.
Asynchronous VLA systems overlap inference and execution or correct action chunks as state changes~\cite{shukor2025smolvla,chen2025fastinslow,tang2025vlash,sendai2025a2c2,guo2026reflex}.
Acting While Understanding also trains for misalignment between slow semantic inference and current actions~\cite{yan2026acting}.
AHA-WAM is a close WAM counterpart: it combines asynchronous video/action execution, cached context and current-observation routing with offset training~\cite{ahawam2026}.
Our focus is a compressed cross-network representation from a fixed-backbone producer and action adaptation across its age distribution.

\textbf{Cloud-edge adaptation and delayed observations.}
Cloud robotics studies the placement of computation under communication constraints~\cite{kehoe2015cloudrobotics,chinchali2019offloading}.
Concurrent control, delay-aware reinforcement learning and delayed-observation world models offer complementary timing and state-estimation mechanisms~\cite{xiao2020concurrent,wang2024signal,karamzade2024worldmodels}.
\method jointly adapts a codec and local action expert with paired fresh/delayed cloud conditions sharing current local observations and action targets.
This couples representation compression with delay tolerance while grounding actions in current sensing.

\section{Method}
\label{sec:method}

\method trains an embodiment-side action expert to consume cloud representations of variable age while grounding each action in current local observations (Fig.~\ref{fig:main}).
This cloud-edge WAM separates foundation-model computation from local action generation through a learned representation interface.
The interface is action-aware: current-action supervision jointly shapes the planning-token codec and the expert that consumes its output across representation ages.

\subsection{Asynchronous Foundation--Action Interface}
\label{sec:prelim}
\label{sec:problem}
\label{sec:interface}

At step $t$, the robot observes camera views $I_t$ and proprioception $p_t$, with instruction $c$ fixed over the episode.
The cloud processes a snapshot $(I_{t-k},p_{t-k})$ and returns planning tokens $z_{t-k}$.
The action expert uses the latest available tokens together with the current robot observation:
\begin{equation}
\label{eq:edgegoal}
\hat a_t=g_\phi(z_{t-k},I_t,p_t,c).
\end{equation}
This interface separates the arrival of a cloud representation from its use for action generation.
The representation remains fixed within one action-denoising call and can be replaced at the next replan.
In the deployment API, payload reception updates a per-session cache; action calls read that cache together with newly supplied local inputs.
An initial cloud payload establishes the cache before the first action call.
The frame-delay evaluator controls the age of the cloud snapshot at each replan, independently of the action denoising computation.
Its age $k$ is not an input to the policy.
All time-varying cloud inputs share timestamp $t-k$; current proprioception enters the action expert separately.

The cloud supplies a scene-level planning representation rather than reconstructing the unobservable present from its delayed observation.
Current views and proprioception ground state-sensitive action decisions on the robot, keeping access to its instantaneous state independent of a network round trip.
Paired-age training teaches the action expert to use that representation across varying ages through the WAM's existing attention interface.

We instantiate this interface using a World Action Model (WAM), whose video and action experts exchange per-layer key--value (KV) states through mixed attention~\cite{yuan2026fastwam,liang2024mot}.
A single video-expert prefill at the clean VAE latent yields
\begin{equation}
\label{eq:cache}
\mathcal C=\{(K_j,V_j)\}_{j=1}^{L},\quad
K_j,V_j\in\mathbb R^{S_v\times d},
\end{equation}
with $L=30$, $S_v=98$ and $d=3072$ on LIBERO.
The cloud computes this representation without generating future video frames.
Directly transmitting $\mathcal C$ would require 36.1\,MB per replan.
The codec instead maps the content-bearing values to one compact representation that the existing action-attention layers can consume.
The cloud prefill is conditioned on the delayed proprioception as well as the image and instruction.
Only the static language context accompanies the planning interface; the edge constructs its proprioceptive context from $p_t$.
Thus, a past robot state can inform the cloud's scene encoding without being substituted for the robot's current state at action generation.

\subsection{Planning-Token Encoding and KV Reconstruction}
\label{sec:codec}

The encoder removes spatial and depth redundancy before transmission:
\begin{equation}
\label{eq:codec}
\begin{split}
M&=\sum_{j=1}^{L}\operatorname{softmax}(\alpha)_j P(V_j),\\
z&=W_{\rm out}\operatorname{GELU}(W_{\rm in}\operatorname{LN}(M)).
\end{split}
\end{equation}
Spatial average-pooling $P$ preserves a two-dimensional token map while reducing the LIBERO patch grid from $7\times14$ to $7\times8$.
Learned coefficients $\alpha$ mix the pooled maps across the 30 layers.
A $3072\to1024\to3072$ bottleneck produces $z\in\mathbb R^{56\times3072}$.
Its 344{,}064 bf16 bytes are exactly $105\times$ smaller than the raw cache, and form the dynamic planning downlink payload.
The static instruction context is cached for the episode.

The edge reconstructs layer-specific attention slots by tied broadcast:
\begin{equation}
\label{eq:edgekv}
K^{\rm plan}_j=s^k_jz,\qquad V^{\rm plan}_j=s^v_jz.
\end{equation}
The 60 learned scalars control each layer's key and value amplitudes.
This reconstruction preserves the action expert's per-layer interface while sharing one transmitted representation across depth.
Sharing the slots across layers still permits different readouts: each action layer forms its own queries from the evolving action states and therefore assigns its own attention weights to the token map.
The shared spatial layout supplies consistent locations to read, while the learned action weights determine how those locations contribute at each action layer.
A separate low-rank K/V decoder is evaluated in the supplementary material.

The codec is optimized for action prediction through the reconstructed slots.
It has no cache-reconstruction target: spatial pooling retains a coarse scene layout, depth mixing removes the layer axis, and the bottleneck learns the features needed by the action consumer.
This choice makes the interface's objective consistent with deployment, where usefulness for current actions determines which remote information should survive compression.

\subsection{Current-Observation Action Grounding}
\label{sec:edge}

The local expert combines cloud context with direct evidence of the robot's current state.
A frozen SigLIP-Base encoder~\cite{zhai2023siglip} produces patch features from each current view.
We select five patches per view by cosine similarity to that view's mean patch feature, giving ten tokens on LIBERO and fifteen on RoboTwin.
A trainable $768\to3072$ projector and per-layer K/V scales convert these representative current-view features into a grounding prefix $(K^{\rm edge}_j,V^{\rm edge}_j)$.
For patch vectors $f_{v,i}$ from view $v$, the selection is
\begin{equation}
\label{eq:select}
\mathcal S_v=\operatorname{Top5}_i\,
\frac{f_{v,i}^{\mathsf T}\bar f_v}{\|f_{v,i}\|\|\bar f_v\|},\qquad
\bar f_v=\frac{1}{N_v}\sum_{i=1}^{N_v}f_{v,i}.
\end{equation}
Here $N_v$ is the number of patches in that view; selection uses visual similarity within the view.
The action queries attend to the concatenated planning, grounding and action states:
\begin{equation}
\label{eq:edgeseq}
\begin{split}
\widetilde K_j&=[K^{\rm plan}_j;K^{\rm edge}_j;k^a_j],\\
\widetilde V_j&=[V^{\rm plan}_j;V^{\rm edge}_j;v^a_j].
\end{split}
\end{equation}
With action queries $q^a_j$, this gives the attention readout
\begin{equation}
\label{eq:mixedattn}
\operatorname{softmax}\!\left(\frac{q^a_j\widetilde K_j^{\mathsf T}}{\sqrt{d_h}}\right)\widetilde V_j,
\end{equation}
where $d_h=128$ is the per-head width.
Current proprioception is encoded as a token and joins the static language context in a separate cross-attention path:
\begin{equation}
\label{eq:edgecontext}
h_t=[c;\operatorname{enc}(p_t)].
\end{equation}
The 1.02B action expert generates a 32-step chunk using ten Euler denoising steps on LIBERO; the controller executes the first ten actions before replanning.
Cloud representations and local observations therefore enter distinct interfaces with distinct temporal roles.
The cloud map can contribute scene and instruction-conditioned context, while the prefix and proprioceptive token update with each local replan.
All ten denoising steps use the same cloud map and current-observation encoding for that call.

\subsection{Paired-Age Action Adaptation}
\label{sec:training}

Training exposes the action expert to the same mismatch it will encounter when cloud computation is remote.
For each current action target $a_t$, we sample a past observation from the same episode with $d\sim\mathrm U\{1,\ldots,\min(D_{\rm train},H_t)\}$, where $H_t$ is the available history.
The shared cloud encoder and codec produce a fresh representation $z_t$ and an aged representation $z_{t-d}$.
Both calls to the action expert receive the same current views, proprioception and instruction.

A shared noise draw $\epsilon$ and diffusion time $\sigma$ define the noisy action $x_\sigma=(1-\sigma)a_t+\sigma\epsilon$ and flow target $u_t=\epsilon-a_t$~\cite{lipman2023flow}.
Writing $v_\phi$ for the expert's velocity prediction, we optimize
\begin{equation}
\label{eq:loss}
\begin{split}
\mathcal L&=(1-\lambda)\mathcal L_{\rm fresh}+\lambda\mathcal L_{\rm stale},\\
\mathcal L_{\rm fresh}&=w(\sigma)\|v_\phi(x_\sigma,\sigma;z_t,I_t,h_t)-u_t\|_2^2,\\
\mathcal L_{\rm stale}&=w(\sigma)\|v_\phi(x_\sigma,\sigma;z_{t-d},I_t,h_t)-u_t\|_2^2.
\end{split}
\end{equation}
Here $w(\sigma)$ is the scheduler's timestep weight.
The fresh branch anchors action adaptation to current cloud features; the stale branch requires successful current actions under aged cloud conditions.
Their shared target trains the interface to combine information of different ages without exposing the delay to the policy.
In particular, the stale branch predicts the current action chunk, rather than the action that was appropriate at $t-d$.
Both branches are supervised directly by that chunk; neither branch uses the other branch's prediction as a target.
Sharing noise and diffusion time also holds the action-denoising problem fixed while changing the cloud condition.
The training signal can consequently adapt both the compressed representation and its local interpretation to the same action distribution.
The stale weight follows $\lambda(s)=0.5\min(s/N_w,1)$, with $N_w$ equal to half the training budget.

The supervision operates in action space, allowing the two cloud representations to differ as the episode evolves.
For example, an object can move between the stale and current snapshots while the demonstrated current action remains the target of both branches.
The common target encourages the learned interface to preserve context useful for that action across the sampled state changes, and gives the local expert current evidence with which to interpret it.
This couples representation compression to temporal adaptation: the codec is trained for the conditions under which its output will be consumed, and the consumer is trained on the representations that will cross the network.

Training updates the full 1.02B action expert and interface modules, including the codec, visual prefix and proprioception encoder.
The video-backbone weights, VAE, SigLIP and text encoder remain fixed.
The action expert is initialized from the released WAM action weights.
On LIBERO, $a_t\in\mathbb R^{32\times7}$ contains the demonstrated future action chunk; adaptation uses 15 epochs (32,544 optimizer steps), AdamW and effective batch size 128.
Fresh and stale branches share parameters throughout training, so their weighted gradients update the same codec and action expert.
The same training construction is instantiated separately for single-arm LIBERO and dual-arm RoboTwin; model and optimization settings appear in the supplementary material.

\section{Experiments}
\label{sec:experiments}

\subsection{Benchmarks and Evaluation Contract}
\label{sec:protocol}

We evaluate action success under aged cloud conditions, identify the training mechanism, and measure deployment cost.
LIBERO provides four ten-task suites of language-conditioned single-arm manipulation~\cite{liu2024libero}.
RoboTwin 2.0 supplies 50 dual-arm tasks with three views and 14-dimensional actions in its \texttt{demo\_clean} setting~\cite{robotwin2025}.
Each window contains 50 trials per task: 2,000 episodes on LIBERO and 2,500 on RoboTwin.
Released baselines use their official checkpoints; \method is trained separately for each benchmark with $D_{\rm train}=20$.

\textbf{Adaptation configuration.}
The reported configuration uses rank-16 producer LoRA~\cite{hu2021lora} alongside the codec and full 1.02B action expert, with approximately 21M trainable interface/LoRA parameters.
The video-backbone weights remain fixed; a fully frozen producer is evaluated as an interface reference in \cref{tab:ablations}.

\textbf{Frame-delay evaluation.}
At every replan, the evaluator samples $k\sim\mathrm U\{1,\ldots,\min(D,H_t)\}$ and retrieves all views and proprioception from the same historical entry.
At $D=0$ or when history is empty, it uses the current observation.
\method ages the cloud input and preserves current local inputs; the baseline audit ages the complete observation stream.
This compares deployment input contracts; controlled variants in \cref{sec:ablations} isolate local freshness and temporal training within the same architecture.
LIBERO chunked policies replan every ten environment steps; systems with other native cadences retain them.
The RoboTwin comparison fixes the execution chunk to eight steps for StarWAM-MoT and \method.
We log realized delays and disclose these differences in the supplementary protocol.

\textbf{Metrics.}
We report macro success $\bar s(D)$ and retention $r(D)=\bar s(D)/\bar s(0)$, computed before rounding.
Equal trials per task make these macro rates equal to pooled success rates.
Wilson intervals describe episode-level success proportions.
Delay windows are $D\in\{0,10,20,40\}$ on LIBERO and $D\in\{0,10,20,40,60,80\}$ on RoboTwin.
Additional LIBERO baseline $D=5$ results appear in the supplementary material.

\subsection{Manipulation with Aged Cloud Representations}
\label{sec:main_results}

\begin{table}[t]
\centering
\caption{\textbf{LIBERO success under frame delay (\%).}
Four-suite macro, 2,000 episodes per cell; retention is $D40/D0$.
Released configurations age the complete stream; \method ages the cloud input and retains current local sensing.
Full per-suite results appear in the supplementary material.}
\label{tab:audit}
\footnotesize
\setlength{\tabcolsep}{3.0pt}
\resizebox{\columnwidth}{!}{%
\begin{tabular}{@{}lrrrrr@{}}
\toprule
System & $D=0$ & $10$ & $20$ & $40$ & Ret. \\
\midrule
FastWAM~\cite{yuan2026fastwam} & 97.1 & 44.7 & 12.6 & 2.7 & 2.8\% \\
StarWAM-MoT~\cite{starwam2026} & 97.4 & 45.5 & 15.2 & 2.9 & 3.0\% \\
StarWAM-SharedDiT~\cite{starwam2026} & 98.3 & 56.1 & 20.5 & 3.4 & 3.5\% \\
OpenWAM~\cite{openwam2026} & 99.2 & 77.1 & 46.6 & 13.4 & 13.5\% \\
\midrule
\textbf{\method} & 91.0 & \textbf{83.7} & \textbf{79.7} & \textbf{70.7} & \textbf{77.7\%} \\
\bottomrule
\end{tabular}}
\end{table}

\begin{figure*}[t]
\centering
\includegraphics[width=\textwidth]{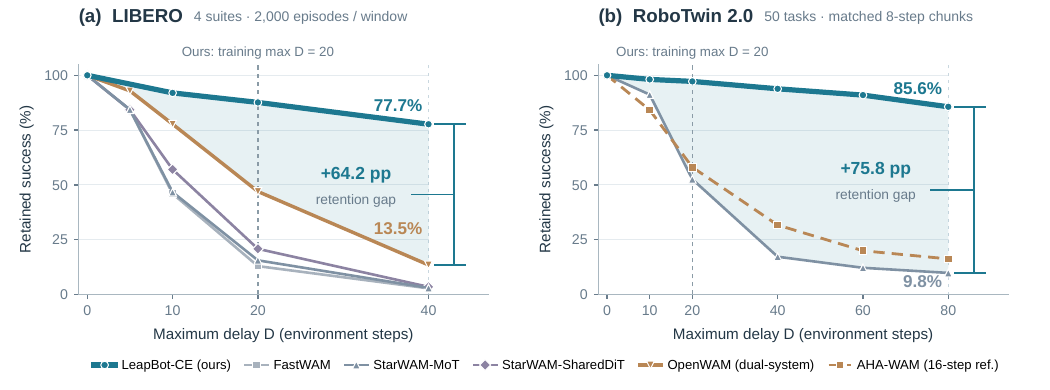}
\caption{\textbf{Retained success under frame delay.}
Each curve shows $100S(D)/S(0)$; absolute success appears in \cref{tab:audit,tab:robotwin}.
\textbf{(a)} Four-suite LIBERO macro (2,000 episodes per window).
\textbf{(b)} Fifty-task RoboTwin macro (2,500 episodes per window), with matched eight-step execution chunks for \method and StarWAM-MoT; dashed AHA-WAM is a 16-step reference.
The split policy preserves current robot inputs while its cloud representation ages; baselines receive aged observation streams.
Vertical dashed markers indicate \method's maximum training delay, $D_{\rm train}=20$.
Shading highlights the comparator gap; brackets quantify endpoint retention differences in percentage points, computed before rounding.
\method retains 77.7\% at $D=40$ on LIBERO and 85.6\% at $D=80$ on RoboTwin, exceeding the respective comparators by 64.2 and 75.8 points.
The RoboTwin endpoint is four times the maximum training delay, $D_{\rm train}=20$.}
\label{fig:curves}
\end{figure*}

\textbf{LIBERO.}
The adapted action expert sustains manipulation beyond the age range used in training (\cref{tab:audit}, Fig.~\ref{fig:curves}(a)).
Success is 90.95\% synchronously and 70.65\% at $D=40$ (1,413/2,000 episodes; Wilson 95\% interval 68.6--72.6\%), yielding 77.7\% retention.
At the trained window $D=20$, retention is 87.6\%.
The four released configurations retain 2.8--13.5\% at $D=40$ under complete-stream aging.
This contrast identifies the value of adapting the observation-to-action interface for a remote producer: strong synchronous policies alone do not provide the same delayed-input behavior.
Realized mean delays are 5.54, 10.59 and 20.47 steps at $D=10,20,40$.
Three additional evaluation-seed repeats of the same checkpoint yield $89.90\pm0.53$\% at $D=0$ and $69.48\pm1.08$\% at $D=40$ (mean $\pm$ sample standard deviation; 2,000 episodes per window and seed).

At $D=40$, success is 81.0\% on Spatial, 75.0\% on Object, 67.2\% on Goal and 59.4\% on Long, corresponding to 84.7/80.0/78.7/66.7\% retention.
The gain spans all four suites, while multi-stage Long tasks remain most sensitive to representation age; full per-suite and per-task results appear in the supplementary material.

\begin{table}[t]
\centering
\caption{\textbf{RoboTwin 2.0: complete 50-task evaluation.}
Macro success (\%), 2,500 episodes per cell; $r(80)=\bar s(80)/\bar s(0)$ is computed before rounding.
Bold compares the matched eight-step rows.
AHA-WAM supports observation-guided routing, but its released adapter requires 16-step chunks.
Baselines age complete input streams; \method preserves current local sensing.}
\label{tab:robotwin}
\footnotesize
\setlength{\tabcolsep}{2.8pt}
\resizebox{\columnwidth}{!}{%
\begin{tabular}{@{}lrrrrrrr@{}}
\toprule
System & $D=0$ & $10$ & $20$ & $40$ & $60$ & $80$ & $r(80)$ \\
\midrule
\multicolumn{8}{@{}l}{\emph{Matched execution chunk: 8 steps}} \\
StarWAM-MoT~\cite{starwam2026} & 85.5 & 78.0 & 45.0 & 14.7 & 10.4 & 8.4 & 9.8\% \\
\textbf{\method} & \textbf{87.7} & \textbf{86.1} & \textbf{85.3} & \textbf{82.3} & \textbf{79.8} & \textbf{75.1} & \textbf{85.6\%} \\
\midrule
\multicolumn{8}{@{}l}{\emph{Reference: required 16-step chunk}} \\
AHA-WAM~\cite{ahawam2026} & 93.5 & 78.7 & 54.3 & 29.6 & 18.6 & 15.2 & 16.2\% \\
\bottomrule
\end{tabular}}
\end{table}

\textbf{RoboTwin.}
The same construction applies to a separately adapted dual-arm expert (\cref{tab:robotwin}, Fig.~\ref{fig:curves}(b)).
With both methods executing eight steps per replan, \method achieves 87.72\% success at $D=0$ and 82.32\% at $D=40$, retaining 93.8\% of synchronous success.
At $D=80$, four times the maximum training delay, success remains 75.12\%, or 85.6\% retention.
StarWAM-MoT retains 9.8\% at this window, giving a 75.8-percentage-point gap under the same execution cadence.
This extends asynchronous cloud-edge control beyond the training delay range to dual-arm manipulation without running the video backbone locally.

\subsection{What Makes the Interface Work?}
\label{sec:ablations}

\begin{table}[t]
\centering
\caption{\textbf{LIBERO mechanism ablations (success \%).}
Each cell contains 2,000 episodes.
$^\dagger$Inference-only change to its checkpoint.
Single-branch random-age removes the always-fresh branch; cloud-free training removes cloud conditioning throughout.
Additional codec variants and control details appear in the supplementary material.}
\label{tab:ablations}
\footnotesize
\setlength{\tabcolsep}{3.5pt}
\resizebox{\columnwidth}{!}{%
\begin{tabular}{@{}lrrrr@{}}
\toprule
\textbf{Variant} & $D{=}0$ & $10$ & $20$ & $40$ \\
\midrule
\textbf{Deployed paired-age codec} & \textbf{91.0} & \textbf{83.7} & \textbf{79.7} & \textbf{70.7} \\
\midrule
\emph{Training construction} & & & & \\
\; Fresh-only ($\lambda_{\max}{=}0$) & 95.3 & 48.6 & 18.9 & 4.4 \\
\; Single-branch random-age & 80.1 & 76.2 & 73.3 & 68.3 \\
\; Stale ramp to $\lambda_{\max}{=}1$ & 88.0 & 85.9 & 81.0 & 73.4 \\
\; Cloud-free training (edge-only) & 71.4 & 71.4 & 71.4 & 71.4 \\
\; w/o cloud proprioception & 90.5 & 81.4 & 77.6 & 67.8 \\
\midrule
\emph{Cloud content and local observations} & & & & \\
\; Cross-episode cloud cache (swap)$^\dagger$ & 64.1 & 56.2 & 50.1 & 38.5 \\
\; Delayed local observations$^\dagger$ & 91.0 & 39.4 & 14.8 & 4.1 \\
\; w/o edge prefix$^\dagger$ & 77.0 & 70.2 & 66.4 & 59.5 \\
\; w/o cloud cache at inference$^\dagger$ & $<$0.1 & $<$0.1 & -- & -- \\
\midrule
\emph{Interface references} & & & & \\
\; Frozen producer, w/o LoRA & 91.5 & 84.3 & 81.2 & 70.1 \\
\; Full cache + pooled grounding (36\,MB) & 91.9 & 85.1 & 79.8 & 69.0 \\
\bottomrule
\end{tabular}}
\end{table}

\textbf{Paired-age training balances action quality across ages.}
Fresh-only training reaches 95.3\% synchronously but 4.4\% at $D=40$ (\cref{tab:ablations}).
A single branch trained with randomly aged cloud inputs restores delayed success to 68.3\%, while paired-age training reaches 70.7\% and raises synchronous success from 80.1\% to 91.0\%.
The paired construction improves absolute success in all four windows: its always-fresh branch anchors action quality while its aged branch trains the same interface for temporal mismatch.
Increasing the stale-weight ramp endpoint to one yields 88.0/73.4\% at $D=0/40$; the deployed endpoint 0.5 balances synchronous and delayed action quality.

\textbf{Cloud context contributes scene-specific information.}
An edge-only expert retrained without cloud input reaches 71.4\% independently of the cloud-delay window.
The cloud-edge model raises success to 91.0/83.7/79.7\% at $D=0/10/20$; at $D=40$, its 70.7\% is comparable to the edge-only model.
Thus cloud context expands task capability over the trained age range, with its contribution diminishing as the representation ages.
Replacing the deployed model's cloud K/V with an intact cache from the preceding episode, while keeping the checkpoint, tensor layout and inference procedure fixed, yields 64.1\% at $D=0$ and 38.5\% at $D=40$.
About 98\% of substitutions pair different initial states of the same task, showing that the interface consumes scene-corresponding content beyond the shared task instruction.

\textbf{Fresh sensing completes the asynchronous interface.}
Aging the local observations along with the cloud input changes success from 83.7/79.7/70.7\% to 39.4/14.8/4.1\% at $D=10/20/40$.
This control identifies current local sensing as a defining part of the cloud-edge deployment contract.
Within that contract, removing the visual prefix changes $D=0/40$ success from 91.0/70.7\% to 77.0/59.5\%.
Together with the fresh-only comparison, these controls separate access to current state from learning to combine it with aged remote context; both support the asynchronous action interface.

\textbf{Compression preserves a useful action interface.}
The full-cache reference and deployed codec achieve 69.0\% and 70.7\% at $D=40$ with 36.1\,MB and 0.34\,MB payloads.
The full-cache reference uses pooled grounding, providing a comparison between complete deployment configurations.
With a fully frozen producer, the codec reaches 91.5/70.1\% at $D=0/40$, close to the deployed recipe's 91.0/70.7\%.
Producer LoRA is thus optional; additional codec variants appear in the supplementary material.
The main deployment gain is a $105\times$ smaller dynamic representation that remains useful for action generation.

\subsection{Hardware Deployment}
\label{sec:realrobot}

\begin{figure*}[t]
\centering
\includegraphics[width=\textwidth]{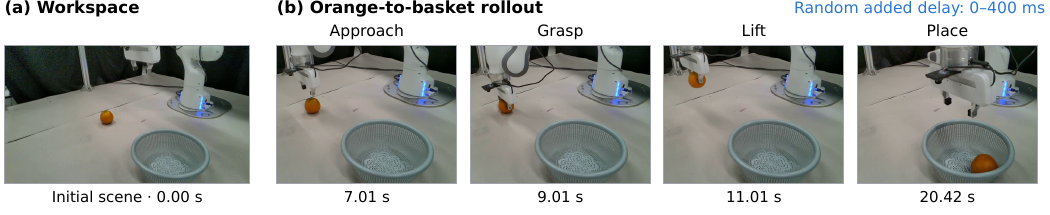}
\caption{\textbf{Real-robot orange-to-basket task under random additional network delay of 0--400\,ms.}
\textbf{(a)} Workspace. \textbf{(b)} Approach, grasp, lift, and place keyframes from one successful rollout; time labels indicate elapsed video time.}
\label{fig:realrobot_demo}
\end{figure*}

The split runs on an RTX 4090D cloud GPU (48\,GB) and Jetson AGX Orin (32\,GB unified memory, 50\,W), connected over campus Wi-Fi.
The cloud hosts the video expert and codec; the Jetson hosts SigLIP, the prefix and the 1.02B action expert.
Batch-one bf16 profiling replays recorded observations and generates 32-action chunks with ten denoising steps.
The timing window covers inference and communication; camera acquisition and actuation are outside it.

\begin{table}[t]
\centering
\caption{\textbf{4090D/Orin latency breakdown (ms).}
Three repeats: GPU and codec KV $n=150$, raw placement $n=60$, independent HTTP downloads $n=150/60$. CUDA-event, placement and download windows are measured separately.}
\label{tab:latency}
\footnotesize
\setlength{\tabcolsep}{5pt}
\resizebox{\columnwidth}{!}{%
\begin{tabular}{@{}l l c c c@{}}
\toprule
\textbf{Stage} & \textbf{Component} & mean & p50 & p95 \\
\midrule
Cloud (4090D) & VAE encode + prefill & \CloudPrefillMean & \CloudPrefillMedian & \CloudPrefillTail \\
              & planning codec & \CloudCodecMean & \CloudCodecMedian & \CloudCodecTail \\
\midrule
Network       & codec payload (0.34\,MB) & \CodecDownloadMean & \CodecDownloadMedian & \CodecDownloadTail \\
              & \;w/o codec: raw cache (36.1\,MB) & \RawDownloadMean & \RawDownloadMedian & \RawDownloadTail \\
\midrule
Edge (Orin)   & SigLIP + prefix projection & \EdgeVisionMean & \EdgeVisionMedian & \EdgeVisionTail \\
              & KV reconstruction & \CodecKvMean & \CodecKvMedian & \CodecKvTail \\
              & \;w/o codec: raw-cache placement & \RawKvMean & \RawKvMedian & \RawKvTail \\
              & 10-step action denoising & \EdgeDenoiseMean & \EdgeDenoiseMedian & \EdgeDenoiseTail \\
\bottomrule
\end{tabular}}
\end{table}

\textbf{Communication and compute.}
Median HTTP payload delivery falls from \RawDownloadMedian\ to \CodecDownloadMedian\,ms on the measured link (\cref{tab:latency,tab:bandwidth}).
Median serial end-to-end latency is \CodecSerialMedian\,s with the codec and \RawSerialMedian\,s with the raw cache, at \CodecSerialRate\ and \RawSerialRate\ completed replans/s.
The Orin action-denoising stage averages \EdgeDenoiseMean\,ms, distinguishing local compute cost from the communication saving.
Action denoising is the largest measured edge cost, making action-model distillation or fewer denoising steps a complementary direction to the codec's communication savings.
Each serial condition has three repeats after warm-up; the supplementary material specifies timing boundaries and sample counts.

\begin{table}[t]
\centering
\caption{\textbf{Measured Wi-Fi throughput (Mbit/s).}
Before and after are means of three 30-second runs per direction; the range spans all six runs.}
\label{tab:bandwidth}
\footnotesize
\setlength{\tabcolsep}{5pt}
\begin{tabular}{@{}l r r c@{}}
\toprule
\textbf{Direction} & \textbf{Before} & \textbf{After} & \textbf{Range} \\
\midrule
Jetson $\to$ cloud & \BeforeUplinkMean & \AfterUplinkMean & \ProfileUplinkMin--\ProfileUplinkMax \\
Cloud $\to$ Jetson & \BeforeDownlinkMean & \AfterDownlinkMean & \ProfileDownlinkMin--\ProfileDownlinkMax \\
\bottomrule
\end{tabular}
\end{table}

\textbf{Real-robot task evaluation.}
LeapBot-CE and FastWAM were fine-tuned with the same recipe using 50 grasping demonstrations.
Across 20 real-robot trials per system and condition, both succeeded in 19/20 (95\%) trials without injected delay.
With random additional network delay from 0--400\,ms, LeapBot-CE succeeded in 17/20 (85\%) trials, compared with 6/20 (30\%) for FastWAM, an observed 55-percentage-point advantage.
Figure~\ref{fig:realrobot_demo} shows one successful LeapBot-CE rollout under the random-delay condition.

\section{Conclusion}
\label{sec:conclusion}

\method introduces an action-aware representation interface for asynchronous cloud-edge world action models.
A planning-token codec compresses a large video expert's internal representation, and paired-age supervision trains a local action expert to combine it with current observations.
The learned interface retains 77.7\% of synchronous success on LIBERO at $D=40$ and 85.6\% on RoboTwin at $D=80$.
These windows are twice and four times the maximum training delay, respectively, while the codec reduces the dynamic planning payload by $105\times$.

This cloud-edge paradigm allows foundation-model capacity and embodiment-side action computation to be developed separately.
It reuses the foundation backbone's weights and concentrates adaptation in the interface and embodiment-side action expert.
The codec removes the backbone's depth dimension from transmission; payload size depends on token count and interface width.
The current evaluation focuses on tabletop manipulation; extending the interface to mobile manipulation is a natural next step.
More broadly, this paradigm points toward shared cloud foundation models serving asynchronous requests from multiple robots, each equipped with its own embodiment-specific action expert.
This offers a path to scaling embodied intelligence by expanding remote model capacity while keeping action adaptation and current-state feedback on each robot.

\FloatBarrier
\section*{LLM Usage Statement}
OpenAI Codex assisted with manuscript organization and language polishing, figure-generation and evaluation scripts, and code debugging under author direction; Doubao and Qwen-Image-2.1 assisted with the conceptual teaser artwork.
The authors verified all content and take full responsibility for the manuscript.

{
    \ifdefined\leapbotarxiv\footnotesize\else\small\fi
    \bibliographystyle{ieeenat_fullname}
    \bibliography{main}
}

\ifdefined\leapbotarxiv%
  \clearpage
  \appendix
  \setcounter{table}{0}%
  \setcounter{figure}{0}%
  \setcounter{equation}{0}%
  \renewcommand{\thesection}{S\arabic{section}}%
  \renewcommand{\thetable}{S\arabic{table}}%
  \renewcommand{\thefigure}{S\arabic{figure}}%
  \renewcommand{\theequation}{S\arabic{equation}}%
  \renewcommand{\theHsection}{supplement.\arabic{section}}%
  \renewcommand{\theHtable}{supplement.\arabic{table}}%
  \renewcommand{\theHfigure}{supplement.\arabic{figure}}%
  \renewcommand{\theHequation}{supplement.\arabic{section}.\arabic{equation}}%
  \twocolumn[{\centering\Large\bfseries
    Supplementary Material\par\vspace{1em}}]%
  \section{Protocol Implementation per System}
\label{suppl:protocol}

\begin{table*}[t]
\centering
\caption{\textbf{LIBERO observation-aging protocol for completed and tracked configurations.}
Chunked FastWAM/StarWAM and \method replan every ten environment steps; OpenWAM retains its native execution cadence.
Delay is measured in environment steps and logged per replan. At $D=0$ or empty history the current observation is used.}
\label{tab:suppl_protocol}
\small
\setlength{\tabcolsep}{5pt}
\resizebox{\textwidth}{!}{%
\begin{tabular}{@{}l l l l l@{}}
\toprule
\textbf{System} & \textbf{Observation contract} & \textbf{Delay sampling} & \textbf{Checkpoint} & \textbf{Episodes / cell} \\
\midrule
FastWAM~\cite{yuan2026fastwam} & full-observation aging & $\mathrm{U}\{1..\min(D,H)\}$ & released & 500 (10$\times$50) \\
StarWAM-MoT~\cite{starwam2026} & full-observation aging & $\mathrm{U}\{1..\min(D,H)\}$ & released & 500 (10$\times$50) \\
StarWAM-SharedDiT~\cite{starwam2026} & full-observation aging & $\mathrm{U}\{1..\min(D,H)\}$ & released & 500 (10$\times$50) \\
OpenWAM dual-system~\cite{openwam2026} & full-observation aging & $\mathrm{U}\{0..D\}$ & released & 500 (10$\times$50) \\
LingBot-VA~\cite{lingbotva2026} & full-observation aging & $\mathrm{U}\{1..\min(D,H)\}$ & released & \textit{pilot: 10} \\
Kairos~\cite{kairos2026} & own LIBERO-Plus protocol & \textit{under verification} & released & \textit{n/a} \\
\midrule
\method (ours) & split: cloud stale / edge fresh & $\mathrm{U}\{1..\min(D,H)\}$ & our recipe & 2{,}000 (4$\times$10$\times$50) \\
\bottomrule
\end{tabular}}
\end{table*}

For single-system baselines the delayed stream is the policy's complete input, matching unmodified execution behind a network.
For \method, only the cloud stage's inputs (image and proprioception of the same $t{-}k$ entry) are delayed; the edge stage always receives current views and proprioception (main-paper Sec.~\mainref{sec:problem}).
Both cloud and edge observations are current at $D=0$.

For RoboTwin, each cell contains 50 tasks with 50 episodes each.
\method delays the cloud's synchronized three-view/proprioceptive snapshot while preserving current local sensing.
StarWAM-MoT and \method use eight-step execution chunks at all six delay windows, $D\in\{0,10,20,40,60,80\}$.
AHA-WAM retains its required 16-action execution chunk because its released adapter advances one complete internal chunk per call and does not support direct eight-step truncation.
AHA-WAM includes observation-guided video-context routing and proprioceptive feedback, but its policy inputs in this audit are aged as a complete stream.
The comparison evaluates these deployed input contracts at controlled frame-age windows and matched eight-step cadence where supported.
The main-paper delayed-local-observation control separately ages \method's local inputs, holding its trained checkpoint fixed.

\begin{table}[t]
\centering
\caption{\textbf{RoboTwin results at the largest delay windows.}
Macro success (\%), 50 tasks and 2,500 episodes per cell. Execution chunk is disclosed for each method; baseline streams are fully aged and \method preserves current local sensing.}
\label{tab:suppl_extended_delay}
\small
\setlength{\tabcolsep}{4pt}
\begin{tabular}{@{}lrrr@{}}
\toprule
System & Chunk & $D=60$ & $D=80$ \\
\midrule
AHA-WAM & 16 & 18.6 & 15.2 \\
StarWAM-MoT & 8 & 10.4 & 8.4 \\
\method & 8 & 79.8 & 75.1 \\
\bottomrule
\end{tabular}
\end{table}

Each system uses the same checkpoint and execution cadence across all six delay windows.

\section{Full Per-Suite Results}
\label{suppl:fulltables}

Rows marked \textsuperscript{o} add \method under the same protocol in the deployed codec configuration (tied broadcast, selected grounding, rank-16 producer adapter; 15-epoch endpoint step\_32544 of the $D_{\mathrm{train}}{=}20$ seed-42 run described in \cref{suppl:impl}; 500 episodes per suite per window).
\method was evaluated at windows $\{0,10,20,40\}$; its $D{=}5$ cells are therefore marked ---.
All tables report absolute success alongside retention. Baselines use released checkpoints and \method uses the trained split configuration; the observation contracts follow \cref{suppl:protocol}.
The LingBot-VA pilot and Kairos protocol rows in Table~\ref{tab:suppl_protocol} are tracked references rather than completed standard-scale comparison cells, and are excluded from the macro averages below.

\begin{table}[t]
\centering
\caption{\textbf{LIBERO-\textsc{spatial} (success \%, 500 episodes/cell).} \emph{Ret.} = retention of $D{=}0$ at $D{=}40$.}
\label{tab:suppl_spatial}
\small
\setlength{\tabcolsep}{3.5pt}
\resizebox{\columnwidth}{!}{%
\begin{tabular}{@{}l cc cc c c@{}}
\toprule
\textbf{System} & 0 & 5 & 10 & 20 & 40 & \emph{Ret.} \\
\midrule
FastWAM & 97.4 & 74.6 & 36.4 & 11.0 & 2.2 & 2.3\% \\
StarWAM-MoT & 98.0 & 74.4 & 35.2 & 13.6 & 1.0 & 1.0\% \\
StarWAM-SharedDiT & 98.2 & 73.4 & 35.4 & 8.8 & 1.2 & 1.2\% \\
OpenWAM dual & 99.6 & 87.6 & 62.2 & 31.2 & 10.4 & 10.4\% \\
\midrule
\method\textsuperscript{o} & 95.6 & --- & 90.2 & 85.6 & 81.0 & 84.7\% \\
\bottomrule
\end{tabular}}
\end{table}

\begin{table}[t]
\centering
\caption{\textbf{LIBERO-\textsc{object} (success \%, 500 episodes/cell).}}
\label{tab:suppl_object}
\small
\setlength{\tabcolsep}{3.5pt}
\resizebox{\columnwidth}{!}{%
\begin{tabular}{@{}l cc cc c c@{}}
\toprule
\textbf{System} & 0 & 5 & 10 & 20 & 40 & \emph{Ret.} \\
\midrule
FastWAM & 99.4 & 91.0 & 43.8 & 2.6 & 0.0 & 0.0 \\
StarWAM-MoT & 99.0 & 92.0 & 49.0 & 7.4 & 0.0 & 0.0 \\
StarWAM-SharedDiT & 99.8 & 92.8 & 71.0 & 24.8 & 0.2 & 0.2 \\
OpenWAM dual & 99.8 & 97.2 & 91.2 & 64.2 & 10.6 & 10.6 \\
\midrule
\method\textsuperscript{o} & 93.8 & --- & 89.4 & 86.4 & 75.0 & 80.0\% \\
\bottomrule
\end{tabular}}
\end{table}

\begin{table}[t]
\centering
\caption{\textbf{LIBERO-\textsc{goal} (success \%, 500 episodes/cell).}}
\label{tab:suppl_goal}
\small
\setlength{\tabcolsep}{3.5pt}
\resizebox{\columnwidth}{!}{%
\begin{tabular}{@{}l cc cc c c@{}}
\toprule
\textbf{System} & 0 & 5 & 10 & 20 & 40 & \emph{Ret.} \\
\midrule
FastWAM & 97.2 & 86.0 & 61.6 & 29.2 & 8.2 & 8.4 \\
StarWAM-MoT & 98.4 & 83.0 & 56.2 & 31.2 & 9.8 & 10.0 \\
StarWAM-SharedDiT & 98.2 & 85.2 & 63.0 & 36.0 & 11.2 & 11.4 \\
OpenWAM dual & 98.8 & 92.6 & 81.4 & 56.4 & 26.0 & 26.3 \\
\midrule
\method\textsuperscript{o} & 85.4 & --- & 77.2 & 75.2 & 67.2 & 78.7\% \\
\bottomrule
\end{tabular}}
\end{table}

\begin{table}[t]
\centering
\caption{\textbf{LIBERO-10 (\textsc{long}) (success \%, 500 episodes/cell).}}
\label{tab:suppl_long}
\small
\setlength{\tabcolsep}{3.5pt}
\resizebox{\columnwidth}{!}{%
\begin{tabular}{@{}l cc cc c@{}}
\toprule
\textbf{System} & 0 & 5 & 10 & 20 & 40 \\
\midrule
FastWAM & 94.4 & 75.6 & 36.8 & 7.4 & 0.4 \\
StarWAM-MoT & 94.0 & 79.0 & 41.4 & 8.4 & 0.8 \\
StarWAM-SharedDiT & 97.0 & 80.0 & 55.0 & 12.2 & 1.0 \\
OpenWAM dual & 98.6 & 91.2 & 73.6 & 34.6 & 6.4 \\
\midrule
\method\textsuperscript{o} & 89.0 & --- & 77.8 & 71.6 & 59.4 \\
\bottomrule
\end{tabular}}
\end{table}

\begin{table}[t]
\centering
\caption{\textbf{Four-suite macro-average (success \%) over all four LIBERO suites at standard scale}; retention is the $D{=}40$ entry over $D{=}0$. These values underlie Fig.~\mainref{fig:curves}(a) of the main paper.}
\label{tab:suppl_macro}
\small
\setlength{\tabcolsep}{3.5pt}
\resizebox{\columnwidth}{!}{%
\begin{tabular}{@{}l cc cc c c@{}}
\toprule
\textbf{System} & 0 & 5 & 10 & 20 & 40 & \emph{Ret.} \\
\midrule
FastWAM & 97.1 & 81.8 & 44.7 & 12.6 & 2.7 & 2.8\% \\
StarWAM-MoT & 97.4 & 82.1 & 45.5 & 15.2 & 2.9 & 3.0\% \\
StarWAM-SharedDiT & 98.3 & 82.9 & 56.1 & 20.5 & 3.4 & 3.5\% \\
OpenWAM dual & 99.2 & 92.2 & 77.1 & 46.6 & 13.4 & 13.5\% \\
\midrule
\method\textsuperscript{o} & 91.0 & --- & 83.7 & 79.7 & 70.7 & 77.7\% \\
\bottomrule
\end{tabular}}
\end{table}

\begin{table*}[t]
\centering
\caption{\textbf{\method per-task success (\%): LIBERO-Spatial and LIBERO-Object.}
Deployed codec configuration, $D_{\mathrm{train}}=20$, 15 epochs (step 32544), seed 42; 50 trials per task and window.}
\label{tab:suppl_per_task}
\footnotesize
\setlength{\tabcolsep}{4pt}
\resizebox{\textwidth}{!}{%
\begin{tabular}{@{}l cccc@{}}
\toprule
\textbf{Task} & \multicolumn{4}{c}{\textbf{Delay window $D$ (steps)}} \\
\cmidrule(lr){2-5}
 & 0 & 10 & 20 & 40 \\
\midrule
\multicolumn{5}{@{}l}{\textit{libero\_spatial}}\\
pick up the black bowl between the plate and the ramekin and place it on the plate & 96 & 92 & 98 & 88 \\
pick up the black bowl next to the ramekin and place it on the plate & 96 & 94 & 92 & 92 \\
pick up the black bowl from table center and place it on the plate & 98 & 90 & 86 & 86 \\
pick up the black bowl on the cookie box and place it on the plate & 96 & 82 & 76 & 72 \\
pick up the black bowl in the top drawer of the wooden cabinet and place it on the plate & 94 & 90 & 84 & 80 \\
pick up the black bowl on the ramekin and place it on the plate & 94 & 94 & 88 & 78 \\
pick up the black bowl next to the cookie box and place it on the plate & 100 & 96 & 100 & 92 \\
pick up the black bowl on the stove and place it on the plate & 96 & 94 & 86 & 76 \\
pick up the black bowl next to the plate and place it on the plate & 96 & 88 & 78 & 72 \\
pick up the black bowl on the wooden cabinet and place it on the plate & 90 & 82 & 68 & 74 \\
\midrule
\multicolumn{5}{@{}l}{\textit{libero\_object}}\\
pick up the alphabet soup and place it in the basket & 96 & 96 & 100 & 80 \\
pick up the cream cheese and place it in the basket & 98 & 92 & 78 & 64 \\
pick up the salad dressing and place it in the basket & 100 & 100 & 98 & 96 \\
pick up the bbq sauce and place it in the basket & 90 & 78 & 90 & 68 \\
pick up the ketchup and place it in the basket & 74 & 74 & 70 & 76 \\
pick up the tomato sauce and place it in the basket & 88 & 80 & 62 & 62 \\
pick up the butter and place it in the basket & 100 & 100 & 100 & 90 \\
pick up the milk and place it in the basket & 92 & 90 & 86 & 72 \\
pick up the chocolate pudding and place it in the basket & 100 & 96 & 98 & 82 \\
pick up the orange juice and place it in the basket & 100 & 88 & 82 & 60 \\
\bottomrule
\end{tabular}}
\end{table*}

\begin{table*}[t]
\centering
\caption{\textbf{\method per-task success (\%): LIBERO-Goal and LIBERO-Long.}
Same configuration and trial counts as Table~\ref{tab:suppl_per_task}; \emph{libero\_10} denotes the long-horizon suite.}
\label{tab:suppl_per_task_goal_long}
\footnotesize
\setlength{\tabcolsep}{4pt}
\resizebox{\textwidth}{!}{%
\begin{tabular}{@{}l cccc@{}}
\toprule
\textbf{Task} & \multicolumn{4}{c}{\textbf{Delay window $D$ (steps)}} \\
\cmidrule(lr){2-5}
 & 0 & 10 & 20 & 40 \\
\midrule
\multicolumn{5}{@{}l}{\textit{libero\_goal}}\\
open the middle drawer of the cabinet & 100 & 96 & 96 & 94 \\
put the bowl on the stove & 94 & 74 & 66 & 50 \\
put the wine bottle on top of the cabinet & 84 & 76 & 78 & 74 \\
open the top drawer and put the bowl inside & 74 & 64 & 70 & 54 \\
put the bowl on top of the cabinet & 98 & 92 & 94 & 92 \\
push the plate to the front of the stove & 100 & 98 & 100 & 96 \\
put the cream cheese in the bowl & 90 & 80 & 76 & 46 \\
turn on the stove & 100 & 98 & 96 & 94 \\
put the bowl on the plate & 96 & 74 & 58 & 56 \\
put the wine bottle on the rack & 18 & 20 & 18 & 16 \\
\midrule
\multicolumn{5}{@{}l}{\textit{libero\_10}}\\
put both the alphabet soup and the tomato sauce in the basket & 96 & 84 & 70 & 48 \\
put both the cream cheese box and the butter in the basket & 98 & 92 & 84 & 56 \\
turn on the stove and put the moka pot on it & 88 & 92 & 94 & 82 \\
put the black bowl in the bottom drawer of the cabinet and close it & 88 & 82 & 76 & 86 \\
put the white mug on the left plate and put the yellow and white mug on the right plate & 74 & 42 & 32 & 24 \\
pick up the book and place it in the back compartment of the caddy & 94 & 94 & 90 & 90 \\
put the white mug on the plate and put the chocolate pudding to the right of the plate & 80 & 52 & 38 & 38 \\
put both the alphabet soup and the cream cheese box in the basket & 92 & 74 & 76 & 42 \\
put both moka pots on the stove & 94 & 82 & 84 & 48 \\
put the yellow and white mug in the microwave and close it & 86 & 84 & 72 & 80 \\
\bottomrule
\end{tabular}}
\end{table*}

\textbf{RoboTwin 2.0 per-task detail.}
\Cref{tab:suppl_robotwin_pertask} reports all 50 tasks across six delay windows, with 50 trials per task and window in the \texttt{demo\_clean} configuration.
StarWAM-MoT and \method use matched eight-step execution; AHA-WAM is the required 16-step reference.
Rows are shaded by \method's per-task retention at $D{=}40$ over its synchronous score: green marks the 29 tasks held at $\ge 95\%$, red the 4 tasks at $\le 60\%$ (\texttt{move\_can\_pot}, \texttt{move\_stapler\_pad}, \texttt{open\_microwave}, \texttt{turn\_switch}); unshaded rows lie in between.
The same rows locate the cross-system contrast: StarWAM-MoT retains 17.2\% of its synchronous macro success at $D{=}40$, while the four tasks AHA-WAM holds at $\ge 95\%$ retention (\texttt{click\_alarmclock}, \texttt{click\_bell}, \texttt{press\_stapler}, \texttt{shake\_bottle}) all lie in \method's green set.

\definecolor{pertaskHold}{RGB}{224,240,229}
\definecolor{pertaskDrop}{RGB}{251,233,229}
\begin{table*}[t]
\centering
\caption{\textbf{RoboTwin 2.0 per-task success (\%) under frame delay: all 50 registry tasks, three systems.}
\texttt{demo\_clean} configuration, 50 trials per task per window; eight-step execution chunks for StarWAM-MoT and \method, and the 16-action chunk required by the released AHA-WAM adapter (\cref{suppl:impl}).
Rows are shaded by \method's per-task retention at $D{=}40$ over its synchronous score: green marks tasks held almost unchanged ($\ge 95\%$, 29 of 50) and red marks the largest drops ($\le 60\%$, 4 of 50); unshaded rows lie in between.}
\label{tab:suppl_robotwin_pertask}
\footnotesize
\setlength{\tabcolsep}{6.0pt}
\resizebox{\textwidth}{!}{%
\begin{tabular}{@{}l cccccc cccccc cccccc@{}}
\toprule
& \multicolumn{6}{c}{\textbf{\method{} (ours, 8-step)}} & \multicolumn{6}{c}{\textbf{AHA-WAM{} (16-step)}} & \multicolumn{6}{c}{\textbf{StarWAM-MoT{} (8-step)}} \\
\cmidrule(lr){2-7} \cmidrule(lr){8-13} \cmidrule(lr){14-19}
\textbf{Task} & 0 & 10 & 20 & 40 & 60 & 80 & 0 & 10 & 20 & 40 & 60 & 80 & 0 & 10 & 20 & 40 & 60 & 80 \\
\midrule
\rowcolor{pertaskHold} \texttt{adjust\_bottle} & 100 & 98 & 100 & 100 & 94 & 92 & 100 & 94 & 84 & 56 & 14 & 12 & 100 & 88 & 54 & 0 & 0 & 0 \\
\texttt{beat\_block\_hammer} & 94 & 94 & 90 & 88 & 78 & 68 & 98 & 46 & 22 & 10 & 0 & 2 & 94 & 92 & 70 & 4 & 0 & 2 \\
\rowcolor{pertaskHold} \texttt{blocks\_ranking\_rgb} & 98 & 100 & 100 & 100 & 100 & 90 & 100 & 90 & 50 & 2 & 0 & 0 & 100 & 96 & 12 & 0 & 0 & 0 \\
\texttt{blocks\_ranking\_size} & 94 & 84 & 86 & 80 & 84 & 78 & 100 & 86 & 44 & 0 & 0 & 0 & 96 & 92 & 8 & 0 & 0 & 0 \\
\rowcolor{pertaskHold} \texttt{click\_alarmclock} & 72 & 100 & 100 & 100 & 100 & 100 & 100 & 100 & 100 & 100 & 98 & 100 & 80 & 72 & 80 & 88 & 70 & 66 \\
\rowcolor{pertaskHold} \texttt{click\_bell} & 98 & 98 & 98 & 100 & 100 & 100 & 100 & 100 & 96 & 98 & 98 & 100 & 84 & 90 & 100 & 96 & 90 & 70 \\
\rowcolor{pertaskHold} \texttt{dump\_bin\_bigbin} & 98 & 98 & 100 & 98 & 96 & 92 & 98 & 72 & 58 & 32 & 22 & 2 & 92 & 72 & 48 & 20 & 2 & 0 \\
\rowcolor{pertaskHold} \texttt{grab\_roller} & 96 & 100 & 98 & 100 & 100 & 100 & 100 & 100 & 98 & 94 & 74 & 46 & 96 & 88 & 88 & 52 & 12 & 4 \\
\texttt{handover\_block} & 86 & 86 & 80 & 74 & 62 & 66 & 90 & 44 & 30 & 2 & 0 & 0 & 44 & 42 & 18 & 0 & 0 & 0 \\
\rowcolor{pertaskHold} \texttt{handover\_mic} & 96 & 100 & 98 & 100 & 100 & 96 & 100 & 62 & 22 & 2 & 0 & 0 & 100 & 98 & 72 & 0 & 0 & 0 \\
\texttt{hanging\_mug} & 70 & 56 & 52 & 56 & 64 & 64 & 86 & 26 & 16 & 0 & 0 & 0 & 30 & 26 & 2 & 0 & 0 & 0 \\
\rowcolor{pertaskHold} \texttt{lift\_pot} & 80 & 90 & 90 & 88 & 64 & 60 & 100 & 98 & 96 & 90 & 40 & 20 & 100 & 96 & 98 & 40 & 2 & 0 \\
\rowcolor{pertaskDrop} \texttt{move\_can\_pot} & 90 & 82 & 70 & 48 & 40 & 46 & 88 & 88 & 80 & 28 & 4 & 0 & 86 & 82 & 18 & 0 & 0 & 0 \\
\rowcolor{pertaskHold} \texttt{move\_pillbottle\_pad} & 92 & 88 & 92 & 92 & 90 & 90 & 100 & 92 & 58 & 16 & 2 & 0 & 100 & 90 & 22 & 0 & 0 & 0 \\
\rowcolor{pertaskHold} \texttt{move\_playingcard\_away} & 100 & 98 & 100 & 100 & 96 & 98 & 100 & 90 & 36 & 18 & 12 & 18 & 100 & 100 & 98 & 12 & 2 & 2 \\
\rowcolor{pertaskDrop} \texttt{move\_stapler\_pad} & 74 & 58 & 72 & 40 & 22 & 18 & 90 & 46 & 18 & 2 & 0 & 0 & 64 & 48 & 12 & 0 & 0 & 0 \\
\rowcolor{pertaskHold} \texttt{open\_laptop} & 96 & 96 & 92 & 94 & 94 & 94 & 98 & 88 & 62 & 66 & 50 & 52 & 84 & 86 & 86 & 74 & 50 & 34 \\
\rowcolor{pertaskDrop} \texttt{open\_microwave} & 74 & 54 & 44 & 30 & 26 & 18 & 70 & 58 & 42 & 32 & 38 & 34 & 20 & 2 & 4 & 2 & 4 & 10 \\
\texttt{pick\_diverse\_bottles} & 74 & 70 & 62 & 60 & 70 & 62 & 86 & 86 & 76 & 32 & 14 & 4 & 72 & 64 & 34 & 2 & 0 & 0 \\
\texttt{pick\_dual\_bottles} & 90 & 86 & 82 & 78 & 86 & 88 & 94 & 94 & 82 & 70 & 30 & 8 & 70 & 66 & 50 & 0 & 0 & 0 \\
\rowcolor{pertaskHold} \texttt{place\_a2b\_left} & 98 & 96 & 98 & 94 & 94 & 94 & 98 & 92 & 58 & 26 & 6 & 2 & 96 & 92 & 24 & 0 & 0 & 0 \\
\rowcolor{pertaskHold} \texttt{place\_a2b\_right} & 92 & 92 & 96 & 96 & 94 & 90 & 88 & 88 & 58 & 16 & 2 & 2 & 98 & 94 & 22 & 0 & 0 & 0 \\
\texttt{place\_bread\_basket} & 94 & 88 & 88 & 84 & 88 & 84 & 96 & 86 & 64 & 42 & 6 & 6 & 98 & 94 & 62 & 16 & 2 & 0 \\
\rowcolor{pertaskHold} \texttt{place\_bread\_skillet} & 64 & 78 & 76 & 80 & 88 & 86 & 92 & 80 & 54 & 30 & 10 & 2 & 94 & 86 & 66 & 2 & 0 & 0 \\
\rowcolor{pertaskHold} \texttt{place\_burger\_fries} & 88 & 94 & 94 & 98 & 98 & 94 & 90 & 100 & 52 & 2 & 0 & 0 & 88 & 86 & 0 & 0 & 0 & 0 \\
\rowcolor{pertaskHold} \texttt{place\_can\_basket} & 62 & 62 & 60 & 60 & 46 & 34 & 78 & 78 & 38 & 6 & 0 & 0 & 76 & 68 & 48 & 0 & 0 & 0 \\
\rowcolor{pertaskHold} \texttt{place\_cans\_plasticbox} & 96 & 84 & 92 & 96 & 94 & 90 & 100 & 80 & 44 & 6 & 2 & 0 & 100 & 96 & 82 & 0 & 0 & 0 \\
\texttt{place\_container\_plate} & 98 & 96 & 98 & 92 & 96 & 98 & 100 & 94 & 66 & 14 & 12 & 0 & 100 & 84 & 54 & 0 & 0 & 0 \\
\texttt{place\_dual\_shoes} & 80 & 80 & 72 & 62 & 64 & 60 & 94 & 76 & 50 & 16 & 0 & 0 & 84 & 74 & 10 & 0 & 0 & 0 \\
\rowcolor{pertaskHold} \texttt{place\_empty\_cup} & 100 & 100 & 100 & 100 & 100 & 94 & 100 & 98 & 66 & 16 & 10 & 0 & 98 & 88 & 72 & 0 & 0 & 0 \\
\texttt{place\_fan} & 90 & 92 & 96 & 70 & 68 & 38 & 96 & 78 & 42 & 10 & 2 & 0 & 92 & 80 & 16 & 0 & 0 & 0 \\
\texttt{place\_mouse\_pad} & 74 & 74 & 66 & 66 & 66 & 48 & 92 & 66 & 30 & 10 & 2 & 0 & 60 & 52 & 16 & 0 & 0 & 0 \\
\rowcolor{pertaskHold} \texttt{place\_object\_basket} & 76 & 92 & 76 & 88 & 84 & 74 & 88 & 74 & 52 & 10 & 0 & 2 & 76 & 72 & 42 & 0 & 0 & 0 \\
\rowcolor{pertaskHold} \texttt{place\_object\_scale} & 94 & 98 & 100 & 98 & 92 & 86 & 94 & 78 & 38 & 6 & 0 & 0 & 92 & 88 & 40 & 0 & 0 & 0 \\
\texttt{place\_object\_stand} & 96 & 90 & 92 & 88 & 88 & 90 & 96 & 82 & 56 & 24 & 2 & 0 & 92 & 86 & 58 & 0 & 0 & 0 \\
\texttt{place\_phone\_stand} & 96 & 90 & 92 & 88 & 98 & 92 & 94 & 60 & 14 & 4 & 2 & 0 & 84 & 88 & 82 & 4 & 0 & 0 \\
\rowcolor{pertaskHold} \texttt{place\_shoe} & 90 & 88 & 86 & 86 & 72 & 56 & 90 & 88 & 82 & 40 & 18 & 6 & 90 & 84 & 46 & 2 & 0 & 0 \\
\rowcolor{pertaskHold} \texttt{press\_stapler} & 86 & 90 & 82 & 88 & 88 & 86 & 98 & 96 & 98 & 98 & 98 & 90 & 88 & 90 & 82 & 56 & 34 & 18 \\
\texttt{put\_bottles\_dustbin} & 92 & 82 & 86 & 76 & 68 & 52 & 90 & 32 & 4 & 0 & 0 & 0 & 88 & 60 & 12 & 0 & 0 & 0 \\
\rowcolor{pertaskHold} \texttt{put\_object\_cabinet} & 94 & 92 & 92 & 90 & 94 & 70 & 92 & 82 & 52 & 24 & 0 & 0 & 84 & 78 & 14 & 0 & 0 & 0 \\
\texttt{rotate\_qrcode} & 92 & 94 & 90 & 62 & 46 & 22 & 98 & 74 & 24 & 2 & 0 & 0 & 94 & 86 & 12 & 0 & 0 & 0 \\
\rowcolor{pertaskHold} \texttt{scan\_object} & 74 & 68 & 70 & 82 & 72 & 70 & 90 & 76 & 60 & 46 & 20 & 2 & 80 & 48 & 26 & 0 & 0 & 0 \\
\rowcolor{pertaskHold} \texttt{shake\_bottle} & 100 & 100 & 100 & 100 & 98 & 100 & 100 & 100 & 96 & 96 & 90 & 90 & 100 & 100 & 96 & 92 & 90 & 76 \\
\rowcolor{pertaskHold} \texttt{shake\_bottle\_horizontally} & 100 & 100 & 100 & 100 & 100 & 100 & 100 & 98 & 100 & 94 & 92 & 88 & 100 & 96 & 100 & 92 & 86 & 82 \\
\texttt{stack\_blocks\_three} & 94 & 84 & 88 & 88 & 86 & 82 & 74 & 42 & 10 & 2 & 0 & 0 & 82 & 68 & 8 & 0 & 0 & 0 \\
\rowcolor{pertaskHold} \texttt{stack\_blocks\_two} & 100 & 100 & 98 & 98 & 96 & 98 & 100 & 92 & 64 & 8 & 0 & 0 & 100 & 100 & 8 & 0 & 0 & 0 \\
\rowcolor{pertaskHold} \texttt{stack\_bowls\_three} & 86 & 84 & 80 & 82 & 64 & 84 & 82 & 64 & 22 & 0 & 0 & 0 & 84 & 62 & 10 & 0 & 0 & 0 \\
\rowcolor{pertaskHold} \texttt{stack\_bowls\_two} & 100 & 94 & 96 & 100 & 98 & 88 & 98 & 86 & 48 & 12 & 2 & 0 & 92 & 82 & 44 & 0 & 0 & 0 \\
\texttt{stamp\_seal} & 70 & 72 & 74 & 64 & 62 & 52 & 100 & 62 & 38 & 10 & 0 & 0 & 86 & 70 & 52 & 0 & 0 & 0 \\
\rowcolor{pertaskDrop} \texttt{turn\_switch} & 38 & 14 & 20 & 14 & 22 & 24 & 68 & 72 & 64 & 60 & 60 & 70 & 68 & 58 & 70 & 82 & 76 & 56 \\
\midrule
\textbf{Macro (50 tasks)} & 87.7 & 86.1 & 85.3 & 82.3 & 79.8 & 75.1 & 93.5 & 78.7 & 54.3 & 29.6 & 18.6 & 15.2 & 85.5 & 78.0 & 45.0 & 14.7 & 10.4 & 8.4 \\
\bottomrule
\end{tabular}}
\end{table*}

\section{\method Implementation Details}
\label{suppl:impl}

\textbf{Two-stage API.}
The reported deployed configuration uses optional producer LoRA; the same interface also supports a fully frozen video producer.
The cloud exposes \texttt{encode\_cloud(image, language, proprio) $\to$ payload}, performing VAE encoding, one prefill pass with fixed backbone weights and trainable LoRA of the video expert at the clean latent (timestep zero), and the planning codec; the edge exposes \texttt{infer\_action\_edge(payload, views, proprio, language) $\to$ action chunk}, performing 10-step Euler integration of the flow-matching action expert.
Each edge call consumes an available payload and current local inputs; the representation is held fixed throughout that denoising call.

\textbf{Model configuration (reported deployment).}
Video expert: Wan2.2 TI2V-5B at its released weights (30 layers, attention width 3072 = 24 heads $\times$ 128, 98 scene tokens per view pair from $224{\times}224$ side-by-side input, $16{\times}16$ patchification), plus a rank-16 LoRA adapter ($\alpha{=}16$) on each attention projection (q, k, v, o), $\approx$11.8M parameters.
Edge action expert: ActionDiT with identical block structure, 1.02B parameters, initialized from the released WAM action weights.
Planning codec (deployed configuration): spatial average-pooling of the value stack over the patch grid ($7{\times}14 \to 7{\times}8$, 56 tokens), learnable softmax depth mixing over the 30 layers, and a $3072 \to 1024 \to 3072$ bottleneck ($\approx$6.3M cloud parameters); the payload is re-instantiated at the edge as per-layer K/V by the tied broadcast with per-layer scales (main-paper Eq.~\mainref{eq:edgekv}, 60 scalars).
The rank-256 low-rank K/V decoder ($\approx$3.1M edge parameters) that decouples addressing from content is an optional refinement evaluated as an ablation, not part of the deployed payload path.
Edge grounding: frozen SigLIP-Base image encoder ($14{\times}14$ patch tokens per view), $m{=}5$ tokens selected per view by cosine similarity to the view's mean patch feature (2 views $\to$ 10 tokens), trainable projector $768 \to 3072$ with per-layer scales ($\approx$2.4M parameters); a trainable linear proprio encoder joins the language context as in the main paper.
The uncompressed-interface reference uses the 36.1\,MB cache and pooled grounding, and is evaluated as a complete configuration in the main-paper ablation table.

\textbf{RoboTwin configuration.}
On RoboTwin 2.0 the same recipe runs with three camera views ($3 \times 5 = 15$ grounding tokens, 60-token payload from a $[6,10]$ pooling grid) and a 14-dimensional joint action space; training initializes from the official Fast-WAM RoboTwin release, uses $D_{\mathrm{train}}{=}20$, and runs five epochs (158{,}206 steps at effective batch 192) with the deployed codec configuration.
All reported RoboTwin evaluations of \method use this checkpoint with eight-step execution chunks.

\textbf{Action and state space.}
Actions are 7-d: delta end-effector pose (position + axis-angle, delta-masked) plus gripper command; proprioception is 8-d (position, axis-angle, gripper joint positions).
A noise-schedule difference is part of the edge recipe: the edge expert uses sigma shift 1.0, whereas the co-located baseline evaluations use 5.0; this setting is fixed across delay conditions within each system.

\textbf{Training hyperparameters.}
\begin{table}[t]
\centering
\caption{\textbf{\method training configuration (four-suite LIBERO recipe, deployed codec configuration).}}
\label{tab:suppl_hparams}
\small
\resizebox{\columnwidth}{!}{%
\begin{tabular}{@{}l l@{}}
\toprule
Task / data & \texttt{libero\_all\_leapbotce\_codec\_lora}, four suites \\
Optimizer & AdamW ($\beta_1{=}0.9$, $\beta_2{=}0.999$) \\
Learning rate & $2.8{\times}10^{-4}$ ($\sqrt{\text{batch}}$-scaled), cosine decay \\
Effective batch size & 128 (8$\times$H200, per-GPU batch 16) \\
Training budget & 15 epochs $=$ 32{,}544 steps \\
Training samples & 277{,}713 paired samples per epoch \\
Delay sampling & $d \sim \mathrm{U}\{1..\min(20, H)\}$, same-entry obs \\
Loss & MSE on flow-matching velocity, main-paper Eq.~\mainref{eq:loss} \\
Stale-loss ramp & $\lambda_{\max}{=}0.5$, ramp over first half (16{,}272 steps) \\
Producer adapter & rank-16 / $\alpha{=}16$ LoRA on video q/k/v/o \\
Trainable set & edge expert 1.02B $+$ $\approx$21M adapters; \\
               & backbone/VAE/SigLIP/text at released values \\
\bottomrule
\end{tabular}}
\end{table}

The dataset loader draws the stale frame from the same episode at $d$ steps before the current frame, with cloud image and cloud proprioception taken from that same timestamp; fresh and stale samples share the noise draw and timestep, and both losses use the scheduler's timestep weighting.

\section{Planning Codec Details}
\label{suppl:adapter}

The codec applies the three operations of main-paper Eq.~\mainref{eq:codec} to the value stack of the prefill.
Parameter count: bottleneck projections $3072{\times}1024 + 1024{\times}3072 \approx 6.3$\,M, one layer norm ($2{\times}3072$), and 30 learnable depth-mixing logits, for $\approx$6.3\,M parameters against the 5B backbone.
At the edge, the per-layer scales $s^k_\ell, s^v_\ell$ (60 scalars, initialized to 1) implement the deployed tied broadcast: the payload is rescaled per layer for K and V without any decoding projection, exploiting the fact that the codec's depth mixing has already collapsed the layer axis.
The rank-256 low-rank K/V decoder ($4 \times (3072{\times}256) \approx 3.1$\,M edge parameters) that decouples attention addressing (K) from content (V) is an optional refinement evaluated as an ablation row; the transmitted payload stays $z$ either way.
The codec receives gradients from both fresh and stale losses, with the backbone weights fixed throughout.
When enabled, producer LoRA receives gradients from both losses from the beginning of action adaptation.
An optional reconstruction decouples keys and values with rank-$r$ projections:
\begin{equation}
\label{suppl:eq:decoder}
\begin{split}
K_j&=s_j^kW^k_\uparrow W^k_\downarrow z,\\
V_j&=s_j^vW^v_\uparrow W^v_\downarrow z.
\end{split}
\end{equation}
The projections are shared across layers, with $r=256$, following the shared-latent principle of multi-head latent attention~\cite{deepseekai2024deepseekv2}.
They add approximately 3.1M edge parameters and leave the payload unchanged.
Fig.~\ref{fig:suppl_scales} visualizes the learned interface parameters of the deployed checkpoint.

\textbf{Payload variants.}
We also measure inference-time pooling-grid retargeting and per-token int8 quantization on the same codec.
The sweep uses five grids and two dtypes, with 20 replans after three warm-up requests per setting on an H800 loopback setup.
\Cref{tab:payload} reports representation size and relative representation error.
The int8 error remains below 1\%; these are representation-level diagnostics, while the task-success results use the trained $7\times8$ bf16 configuration.
\begin{table}[t]
\centering
\caption{\textbf{Zero-shot payload variants of the deployed codec (measured).}
Each variant re-targets the trained codec's pooling grid or quantizes its payload at inference time; no retraining.
Payload counts representation bytes, including per-token scales for int8 and excluding message framing; \emph{z err} is the relative error of the dequantized int8 representation; \emph{vs.\ raw} is the raw 30-layer K/V cache (36.1\,MB) divided by it.}
\label{tab:payload}
\footnotesize
\setlength{\tabcolsep}{3pt}
\resizebox{\columnwidth}{!}{%
\begin{tabular}{@{}l c c c c@{}}
\toprule
\textbf{Variant} & \textbf{Tokens} & \textbf{Payload (kB)} & \textbf{vs.\ raw} & \textbf{\emph{z} err (\%)} \\
\midrule
7$\times$8 bf16 (deployed) & 56 & 344.1 & 105$\times$ & -- \\
7$\times$8 int8 & 56 & 172.3 & 210$\times$ & 0.96 \\
5$\times$6 bf16 & 30 & 184.3 & 196$\times$ & -- \\
5$\times$6 int8 & 30 & 92.3 & 391$\times$ & 0.97 \\
4$\times$4 bf16 & 16 & 98.3 & 367$\times$ & -- \\
4$\times$4 int8 & 16 & 49.2 & 734$\times$ & 0.96 \\
3$\times$4 bf16 & 12 & 73.7 & 490$\times$ & -- \\
3$\times$4 int8 & 12 & 36.9 & 979$\times$ & 0.98 \\
2$\times$3 bf16 & 6 & 36.9 & 980$\times$ & -- \\
2$\times$3 int8 & 6 & 18.5 & 1958$\times$ & 0.99 \\
\bottomrule
\end{tabular}}
\end{table}

\begin{figure*}[t]
    \centering
    \includegraphics[width=\textwidth]{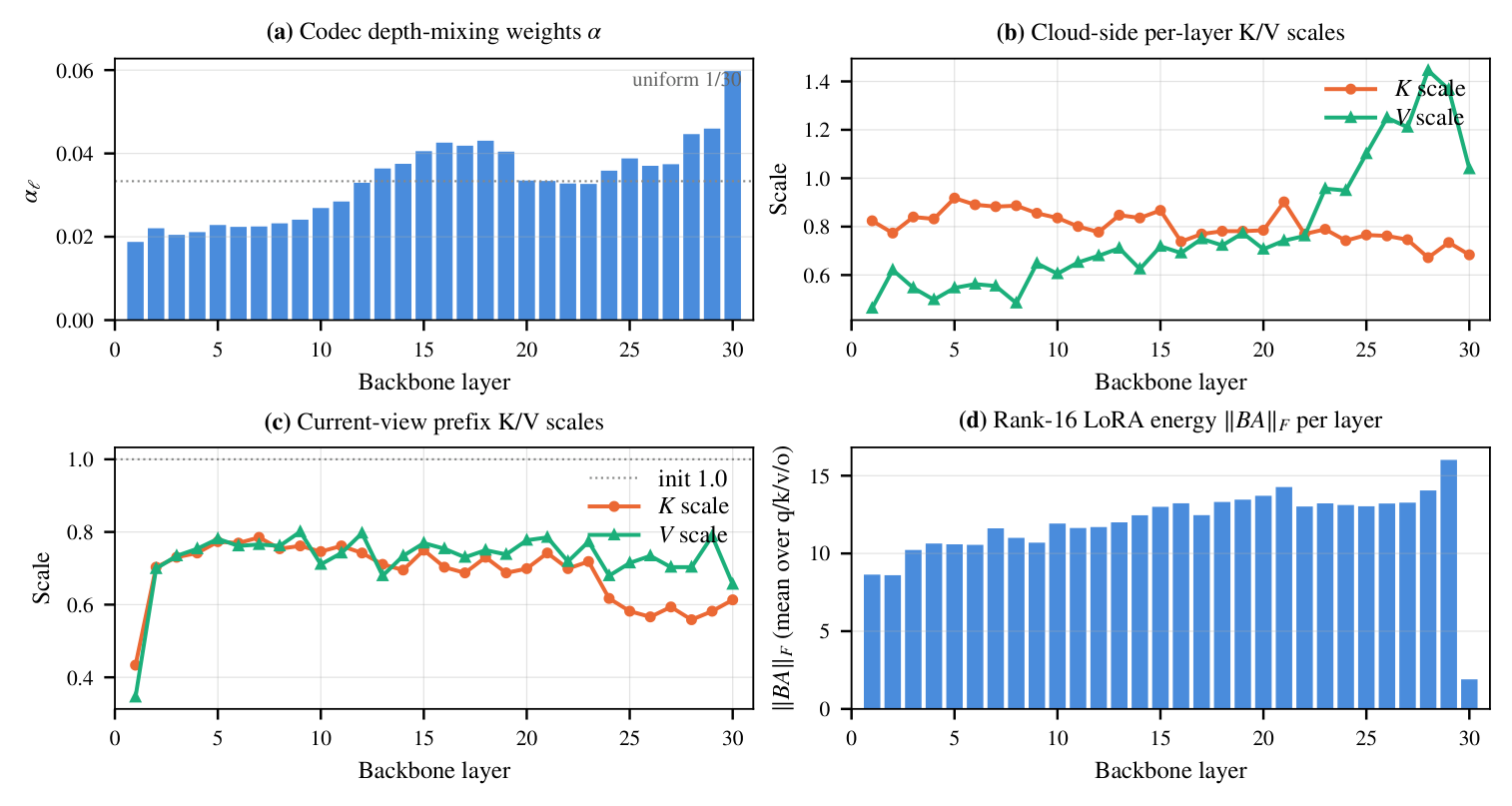}
    \caption{\textbf{Learned interface parameters of the deployed checkpoint (step 32544).}
    \textbf{(a)}~Codec depth-mixing distribution $\alpha$ (softmax of the learned logits over the 30 backbone layers): the pooling weights the depth axis non-uniformly, with the maximum at the deepest layer.
    \textbf{(b)}~Layer-wise K/V reconstruction scales for the cloud planning representation.
    \textbf{(c)}~Per-layer K/V scales of the current-view prefix: all 60 scalars train below their initialization $1.0$, attenuating the fresh visual readout per layer.
    \textbf{(d)}~Rank-16 LoRA energy $\lVert BA \rVert_F$ per backbone layer (mean over the q/k/v/o projections), showing where the co-adaptation concentrates.}
    \label{fig:suppl_scales}
\end{figure*}

\section{Realized-Delay Audit and Reproducibility}
\label{suppl:audit}

Every evaluation writes, per cell: the full list of realized per-replan delays, their mean, and a histogram (\texttt{delay\_samples}, \texttt{delay\_mean}, \texttt{delay\_histogram}).
The delay sampler uses an independent NumPy random state seeded as $1234 + \text{episode index}$.
Action sampling uses a Torch generator initialized with the configured policy seed.
The recorded delay sequence supports inspection of representation ages alongside task success.
Example realized means under the requested window $D$: FastWAM on LIBERO-\textsc{spatial} reaches 2.97 steps at $D{=}5$ and 5.54 at $D{=}10$ (the history cap limits early-episode requests); \method's standard-scale runs realize 5.54 / 10.59 / 20.47 at $D{=}10/20/40$.

\begin{figure*}[t]
    \centering
    \includegraphics[width=\textwidth]{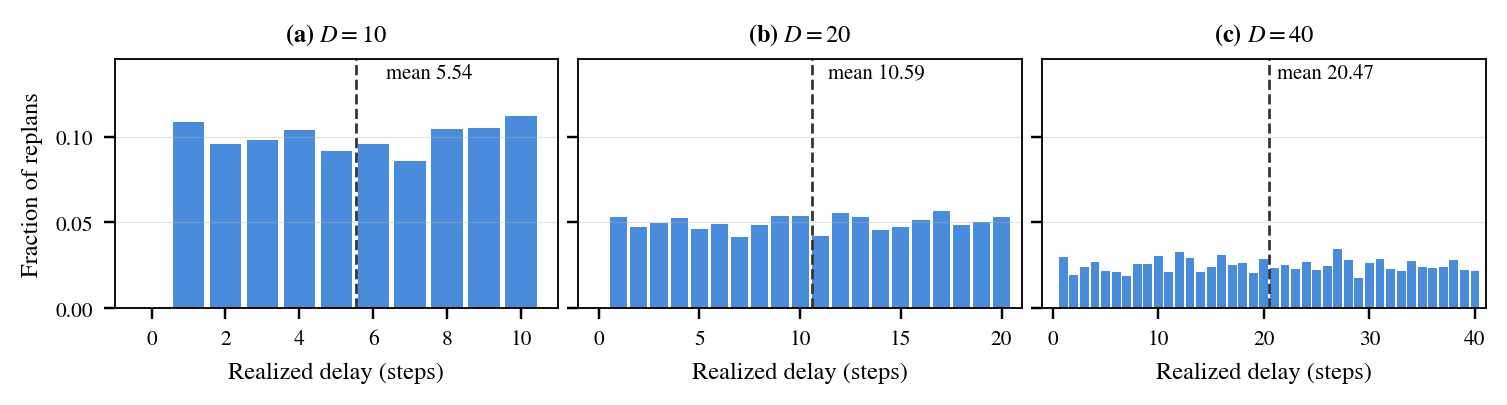}
    \caption{\textbf{Realized-delay distributions of the deployed \method runs} (four LIBERO suites pooled; one panel per requested window).
    \textbf{(a)} $D=10$; \textbf{(b)} $D=20$; \textbf{(c)} $D=40$.
    Dashed lines mark the realized means (5.54 / 10.59 / 20.47 steps), the realized ages associated with the main-paper delay curves; the lower tail reflects the history cap $k \le H_t$ in early episodes.}
    \label{fig:suppl_hist}
\end{figure*}

\section{Training and Interface Analysis}
\label{suppl:ablation}

\textbf{Matched training construction.}
The deployed, fresh-only, single-branch random-age and cloud-free training variants all use 15 epochs, 32,544 optimizer steps and the same optimizer schedule on LIBERO.
The random-age variant makes one action-prediction call with a sampled cloud age, whereas the paired construction combines fresh and aged calls for the same current target.
They match data and optimizer steps; the paired objective uses two branch evaluations per step.
Cloud-free training removes planning KV throughout training and evaluation, while retaining current visual grounding, proprioception and language.
Its 71.4\% success is identical across windows because the aged cloud input is unused.
This retrained control differs from deleting planning KV from the deployed checkpoint at inference, which yields 1/2,000 successes at both $D=0$ and $D=10$.
Larger windows for the latter control were not run and remain marked -- in the main table.

\textbf{Scene correspondence and observation age.}
The cross-episode control substitutes a complete cloud cache from the preceding episode on each worker, while retaining the checkpoint, tensor dimensions, attention layout and current local inputs.
Approximately 98\% of substitutions pair different initial states of the same task; the first episode on each worker supplies its own cache for warm-up (at most 0.2\% of episodes).
This tests scene correspondence under an intact cloud representation.
The substituted cache retains its own positional structure and values; its norms are not matched to those of the current cache.
The delayed-local control instead keeps the cloud stream unchanged and ages local visual and proprioceptive inputs with the same delay window.
Its $D=0$ task counts exactly match the deployed row, while its delayed windows quantify the effect of losing current local feedback.

\begin{table}[t]
\centering
\caption{\textbf{Cross-episode cloud-cache control by suite (success \%).}
Each cell contains 500 episodes. The intact preceding-episode cloud cache replaces the current cache; local observations remain current.}
\label{tab:suppl_swap}
\small
\setlength{\tabcolsep}{4pt}
\begin{tabular}{@{}lrrrr@{}}
\toprule
Suite & $D=0$ & $10$ & $20$ & $40$ \\
\midrule
Spatial & 58.8 & 44.2 & 43.0 & 36.6 \\
Object & 78.8 & 71.6 & 59.8 & 39.6 \\
Goal & 63.4 & 56.4 & 48.0 & 42.0 \\
Long & 55.4 & 52.4 & 49.4 & 35.8 \\
\bottomrule
\end{tabular}
\end{table}

\textbf{Evaluation-seed variability.}
Three additional evaluations reuse the seed-42 trained checkpoint and vary the evaluation seed to 1235, 1236 and 1237.
Their macro success is $89.90\pm0.53$, $83.53\pm0.75$, $79.63\pm0.88$ and $69.48\pm1.08$\% at $D=0,10,20,40$ (mean $\pm$ sample standard deviation over these three repeats).
Each repeat contains 2,000 episodes per window and uses the benchmark's fixed initial states.
These statistics characterize evaluation and delay-sampling variability for a fixed learned model.

The codec family in \cref{tab:suppl_codec_family} varies producer adaptation, KV reconstruction and current-view token selection.

\begin{table}[t]
\centering
\caption{\textbf{Codec design family (LIBERO success \%).}
Each cell contains 2,000 episodes; frozen-producer variants use 11.5 epochs.}
\label{tab:suppl_codec_family}
\footnotesize
\setlength{\tabcolsep}{3pt}
\resizebox{\columnwidth}{!}{%
\begin{tabular}{@{}lrrrr@{}}
\toprule
Variant & $D=0$ & $10$ & $20$ & $40$ \\
\midrule
Tied, selected prefix, frozen producer & 91.5 & 84.3 & 81.2 & 70.1 \\
Rank-256 K/V decoder, frozen producer & 89.9 & 85.1 & 81.7 & 70.5 \\
Grid prefix selection, frozen producer & 88.3 & 81.2 & 77.4 & 68.6 \\
Deployed codec + producer LoRA & 91.0 & 83.7 & 79.7 & 70.7 \\
\bottomrule
\end{tabular}}
\end{table}

\textbf{Training factors.}
Setting the stale-loss endpoint to zero changes LIBERO success from 91.0/70.7\% to 95.3/4.4\% at $D=0/40$.
Setting the endpoint to one retains the same ramp from zero, so this variant reaches stale-only weighting after the ramp rather than using it throughout training.
It yields 88.0/73.4\% at $D=0/40$.
Removing cloud proprioception in both training and evaluation produces 90.5/67.8\%.
These settings change the learned conditioning distribution while keeping the current edge observation available.

\textbf{Interface factors.}
In the frozen-producer family, tied top-$k$ and rank-256 reconstruction yield 70.1\% and 70.5\% at $D=40$.
Uniform-grid selection yields 68.6\%.
The deployed configuration yields 70.7\%.
The frozen-producer results show that the learned interface is effective without producer LoRA.
Removing the deployed configuration's visual prefix at inference changes $D=0/40$ success to 77.0/59.5\%; the retained proprioception and language continue to enter cross-attention.
This comparison locates the prefix's effect in absolute action success across representation ages.

\section{Qualitative Examples}
\label{suppl:qualitative}

\begin{figure}[t]
    \centering
    \includegraphics[width=\columnwidth]{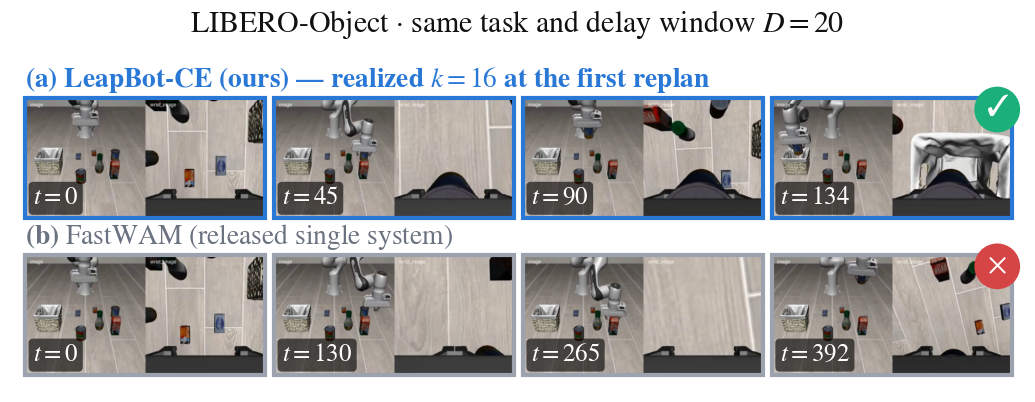}
    \caption{\textbf{LIBERO-Object qualitative examples under $D=20$.}
The two rows show the same task in separate evaluation episodes, with agent/wrist views paired in each frame.
\textbf{(a)} \method completes the pick-and-place; its first replan uses a representation aged by $k=16$.
\textbf{(b)} FastWAM grasps an empty location and fails the episode. The examples illustrate the evaluated input contracts.}
\label{fig:qualitative}
\end{figure}

\section{Hardware Profiling Protocol}
\label{suppl:hardware}

The cloud device is an RTX 4090D GPU with 48\,GB memory; the edge is a Jetson AGX Orin with 32\,GB unified memory in 50\,W mode.
Both communicate over campus Wi-Fi.
We replay two pre-resized $224\times224$ RGB LIBERO views with a fixed eight-dimensional proprioceptive input.
The model uses batch size one, bf16 arithmetic and ten Euler denoising steps to return a $32\times7$ action chunk.
The measured window covers observation packing, inference, communication and action return; source-frame acquisition/resizing and actuation are outside this replay benchmark.

Each serial configuration has three repeats.
The codec uses 50 measured replans after five warm-up requests per repeat; the raw-cache reference uses 20 after two.
Prompt encoding and session initialization precede timing.
CUDA events measure GPU stages, and the edge host's monotonic clock measures KV reconstruction or raw-cache placement.
Raw placement includes unpacking, host-to-device copies and cache assembly; codec reconstruction measures its tensor reconstruction step.
Independent model-free HTTP downloads use the same counts and measure complete transfer transactions including HTTP overhead.
The Jetson client's monotonic clock measures end-to-end serial inference, avoiding subtraction of clocks on different hosts.
The stage windows are therefore interpreted individually rather than summed.

Bandwidth is measured with three 30-second tests per direction both before and after profiling.
The mean cloud-to-Jetson throughput is 86.94\,Mbit/s before and 93.65\,Mbit/s after, while the reverse direction is 11.37 and 13.44\,Mbit/s.
The main-paper latency and bandwidth tables report these measurements alongside the model stages.
The orange-to-basket figure shows one successful LeapBot-CE rollout with random additional delay in the range 0--400\,ms; its time labels are elapsed video times. The main paper reports 20 trials per system and delay condition for LeapBot-CE and FastWAM.

\section{Artifact Availability}
\label{suppl:artifacts}
The implementation and evaluation artifacts comprise the cloud/edge interface, paired-age training recipe, benchmark configurations, per-task success counts, delay logs and profiling data.
The source-data tables in this supplement support the reported aggregate results.
\fi

\end{document}